\pdfoutput=1
\documentclass[11pt,a4paper]{article}
\usepackage[margin=0.90in,top=0.88in,bottom=0.88in]{geometry}
\usepackage{float,amsmath,amssymb,graphicx,booktabs,array,longtable,hyperref,fancyhdr,caption,placeins,etoolbox}
\makeatletter
\patchcmd{\LT@output}{\copy\LT@foot\vss}{\copy\LT@foot\vfil}{}{}
\patchcmd{\LT@output}{\copy\LT@foot\vss}{\copy\LT@foot\vfil}{}{}
\makeatother
\usepackage[T1]{fontenc}
\usepackage[utf8]{inputenc}
\usepackage{mathptmx}
\usepackage[scaled=0.92]{helvet}
\usepackage{courier}
\usepackage{microtype}
\hypersetup{colorlinks=true,allcolors=black}
\usepackage[table]{xcolor}
\usepackage{needspace}
\definecolor{ncsInk}{HTML}{0D1117}
\definecolor{ncsHdrBg}{HTML}{EDEDED}
\definecolor{ncsZebra}{HTML}{F6F6F6}
\definecolor{ncsRule}{HTML}{CCCCCC}
\arrayrulecolor{ncsInk}
\AtBeginEnvironment{longtable}{\sffamily\color{ncsInk}}
\AtBeginEnvironment{tabular}{\sffamily\color{ncsInk}}
\hypersetup{pdftitle={Identifiability of counterfactual physical responses under partial observation},pdfauthor={},pdfsubject={PhysCast | Identifiability of counterfactual responses},pdfkeywords={PhysCast, equation-conditioned diffusion, compositional physical prediction},pdflang={en-US}}

\begin{document}

{\centering\LARGE\bfseries Identifiability of counterfactual physical responses under partial observation\par}\vspace{10pt}

\noindent\textbf{Tianyi Yu}\(^{1,2}\) and \textbf{Lilin Wang}\(^{1,2,*}\)

\noindent{\small \(^{1}\)State Key Laboratory of Ocean Sensing \& Ocean College, Zhejiang University, Zhoushan 316021, China.}

\noindent{\small \(^{2}\)Institute of Fundamental and Transdisciplinary Research, Zhejiang University, Hangzhou 310058, China.}

\noindent{\small \(^{*}\)e-mail: lilin.wang@zju.edu.cn}\vspace{6pt}

\needspace{11\baselineskip}

\phantomsection
\section*{Abstract}
\addcontentsline{toc}{section}{Abstract}

When an intervention alters a physical system's governing law, nature follows only one trajectory, leaving the alternative unseen. Predicting the difference between those two futures from sparse, noisy pre-intervention measurements depends first on what the observations themselves make identifiable. We formalize observational equivalence and response ambiguity, prove a model-independent minimax error floor, and establish a linear noiseless identifiability criterion. To separate observation limits from numerical propagation and learned correction, we introduce PhysCast, a dual-path framework pairing an executable physical solver with a graph-coupled Physical-Exchange Diffusion Transformer (PX-DiT). Across six canonical partial differential equations, honouring the sensor operator during initialization reverses a frozen corrector's unanimous sweep from 576/576 wins to 0/576, and matched five-seed retraining attributes 89\% of the initial margin to repairing interpolation artefacts. Further stress tests pinpoint where learned sub-grid closure outperforms classical assimilation as unresolved physics grows, expose a false self-consistency trap under misspecified equations, and demonstrate that moving sensors or changing the measured physical quantity shrinks response ambiguity before any neural weight is trained. Audited engineering archives serve strictly as independent passive checks rather than randomized physical intervention trials. Observation-limited identifiability thus sets the primary physical ceiling on counterfactual prediction.

\needspace{11\baselineskip}

\phantomsection
\section*{Introduction}
\addcontentsline{toc}{section}{Introduction}
\label{sec:introduction}

Predicting how a physical system responds when its governing law changes is a fundamentally different problem from forecasting passive evolution. A controller alters flow forcing, a coastal breakwater reshapes incoming waves, or an operating policy reconfigures a wind farm. At the moment of intervention, the system occupies a single hidden state, yet nature runs only one branch: the old-law future and the new-law future can never both be observed. What matters for science and engineering is their difference, the counterfactual physical response.\textsuperscript{\hyperlink{ref:1}{1}} Estimating that unseen difference from sparse, noisy pre-intervention readings demands more than a sharp integrator. It asks what the measurements themselves make knowable. Partial observations make this question acute because they can hide state differences that sit quietly before a fork and erupt afterward. Two fine-scale tracer fields can produce identical block-averaged sensor readings for arbitrarily long times, yet shoot in opposite directions the moment transport reverses or a coupling channel breaks. By contrast, an unobserved mode that cancels identically between the old-law and new-law branches does no harm at all. Counterfactual predictability is therefore governed by how widely responses diverge across all physically admissible states consistent with the sensor record, and only loosely by total state uncertainty.

Scientific machine learning has transformed passive physical forecasting through Earth-system foundation models,\textsuperscript{\hyperlink{ref:2}{2}--\hyperlink{ref:4}{4}} hybrid dynamical cores,\textsuperscript{\hyperlink{ref:5}{5},\hyperlink{ref:6}{6}} neural operators\textsuperscript{\hyperlink{ref:7}{7}--\hyperlink{ref:10}{10}} and compositional generative architectures.\textsuperscript{\hyperlink{ref:11}{11}--\hyperlink{ref:13}{13}} Those successes make it tempting to pair learned models with executable equations, yet a single post-intervention trajectory score blends three very different mechanisms: accurate numerical propagation of the new law, neural repair of an initial state that violated the sensor operator, and genuine sub-grid closure missing from a coarse solver. Recent meta-analyses warn that weak numerical baselines and forgiving evaluation protocols can inflate apparent neural gains in fluid benchmarks.\textsuperscript{\hyperlink{ref:14}{14}} Generative branching frameworks such as PhysDial probe conditional responsiveness to altered forcing,\textsuperscript{\hyperlink{ref:15}{15}} while RealPDEBench confronts neural surrogates with laboratory instruments.\textsuperscript{\hyperlink{ref:16}{16}}

Here we tackle two linked questions: how large is the irreducible uncertainty in a counterfactual response when distinct pre-intervention states look identical to the sensors, and how can computational experiments disentangle that observation limit from numerical propagation and learned correction? For the first question, we formalize observational equivalence and response ambiguity, prove a deterministic minimax lower bound, and state a necessary-and-sufficient null-space criterion strictly scoped to finite-dimensional linear noiseless dynamics rather than general nonlinear, noisy flows. For the second, we introduce PhysCast, a dual-path framework pairing an executable numerical solver (handling differential operators, directed inter-field exchanges and explicit boundary stencils) with a permutation-equivariant, graph-coupled Physical-Exchange Diffusion Transformer (PX-DiT) that outputs zero-mean deterministic corrections and sampleable residuals. Crossing old and new laws independently across the solver and corrector (arms OO, ON, NO and NN), alongside alternative state reconstructions, boundary shifts\textsuperscript{\hyperlink{ref:17}{17}} and routing-replacement falsification,\textsuperscript{\hyperlink{ref:18}{18},\hyperlink{ref:19}{19}} isolates every mechanism cleanly (\hyperref[fig:1]{Fig.~1}). We audit this separation across six canonical partial differential equations, check wave-flume, wind-farm and wind-tunnel archives strictly as passive evaluations, and test how intervention-targeted sensor placement and observable switching contract response ambiguity before any neural weight is trained.

\begin{figure}[!htbp]\centering
\renewcommand{\thefigure}{\arabic{figure}}
\setcounter{figure}{0}
\includegraphics[width=\linewidth,height=.72\textheight,keepaspectratio]{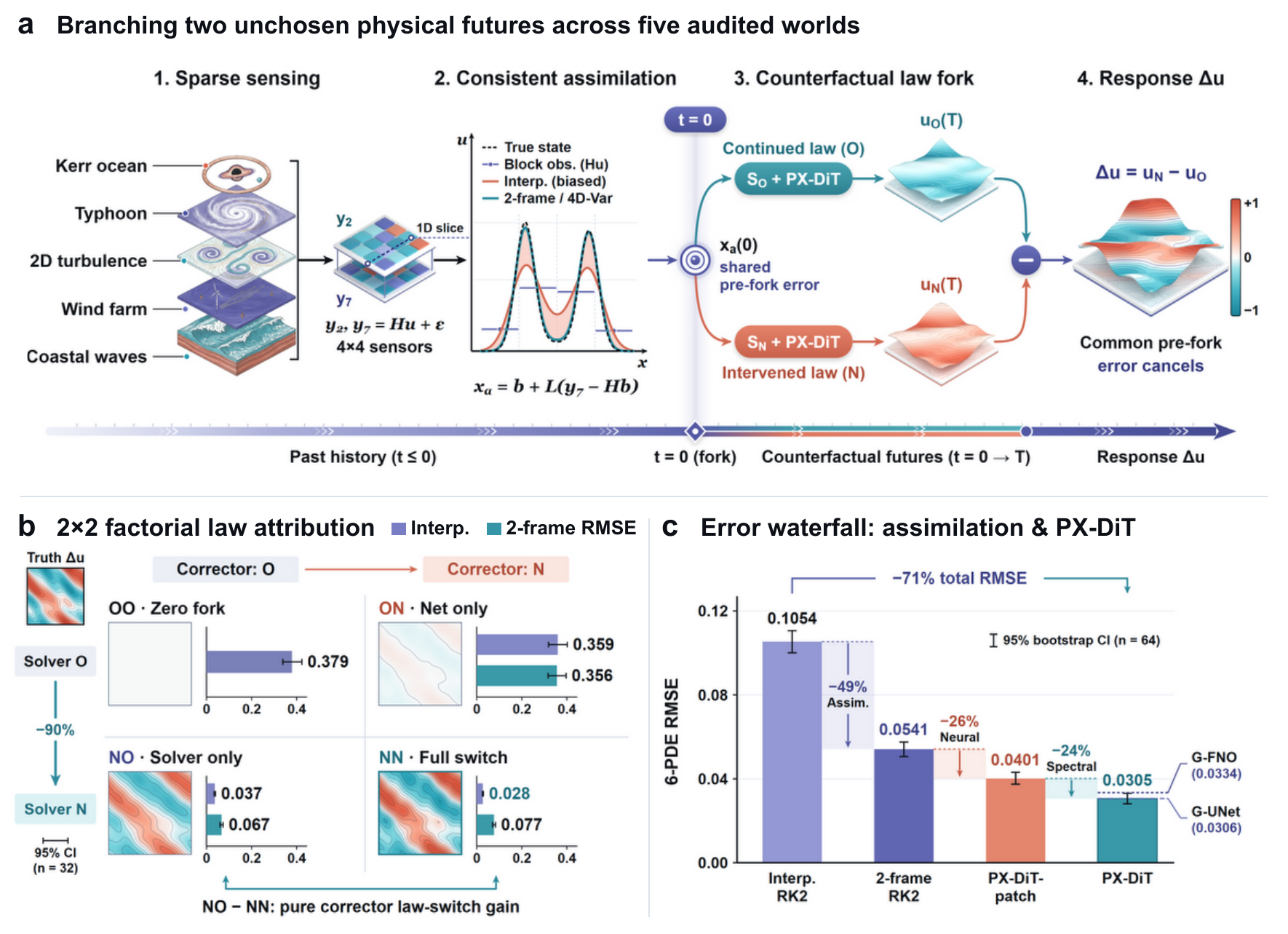}\caption{Branching two physical futures from one sparse sensor history across five physical worlds. a, Multi-physics domains audited in this study (coastal breaking waves and seabed, offshore wind turbines and sensor buoys, two-dimensional turbulence and sheared transport, Western Pacific typhoons, and relativistic Kerr tidal orbits) feed noisy 4\ensuremath{\times}4 block observations reconstructed either by block-centre interpolation or by observation-consistent two-frame or 4D-Var analysis, then forked at \(t=0\) under continued (O) and intervened (N) laws so common pre-fork errors cancel in the response \(\Delta u = u_N - u_O\). b, Two-by-two factorial attribution assigning O or N independently to the numerical solver (rows) and neural corrector (columns), pairing real \(\Delta u\) fields with 32-origin transport-reversal RMSE (interpolation vs. two-frame). Comparing NO against NN isolates the corrector's pure law-switching contribution. c, Quantitative decomposition of six-PDE equal-weight lead-2 RMSE (64 fresh origins, five independent seeds): consistent reconstruction alone cuts bare RK2 error nearly in half (0.1054 to 0.0541), and removing stride-4 patch seams from PX-DiT-patch (0.0401) in spectral-gated PX-DiT (0.0305, \ensuremath{-}23.9\%) places it first overall ahead of Graph-FNO (0.0334) and Graph-U-Net (0.0306, \mbox{\href{PhysCast_Supplement_arXiv.pdf\#NoteS11}{Supplementary Note S11}}).}\label{fig:1}\end{figure}

The Results trace this arc in three stages. First, we establish the dual-path architecture, contrast controlled equations with real engineering archives, and show how observation-consistent initialization overturns apparent neural sweeps while crossed law swaps isolate solver execution from learned conditioning. Second, through transfer tests, multi-step rollouts, matched five-seed retraining, spectral diagnosis, unresolved-closure sweeps, boundary shifts and routing falsification, we chart the exact boundaries where hybrid neural closure delivers verified gains. Finally, we turn identifiability into an experimental design principle, showing why both sensor placement and the measured physical quantity should target the planned intervention rather than passive state reconstruction.

\needspace{11\baselineskip}

\phantomsection
\section*{Results}
\addcontentsline{toc}{section}{Results}
\label{sec:results}

\phantomsection
\subsection*{A dual-path physical model makes counterfactual interventions auditable}
\addcontentsline{toc}{subsection}{A dual-path physical model makes counterfactual interventions auditable}

Feed the same smooth concentration peak into heat diffusion and linear advection, and it reacts in opposite ways. Diffusion reads curvature and flattens the crest on contact, whereas advection reads slope and shifts both flanks sideways while leaving the peak height untouched to first order. Scalar parameters such as diffusivity or flow speed name the medium, yet only acting with the differential operators on the live field reveals where rapid change is about to strike. PX-DiT therefore reads both normalized scalar coefficients and the local and inter-field rates evaluated directly from the prescribed equation. Across coupled scalar fields \(u_i\) sharing a spatial mesh, our canonical family is written as

\begin{equation}\label{eq:1}
\partial_t u_i=\sum_k c_{ik}\mathcal D_k[u_i]+\sum_j A_{ij}(u_j-u_i).
\end{equation}

The first sum blends anisotropic diffusion, linear advection, cubic reaction, viscous Burgers steepening and fourth-order biharmonic damping. The second encodes directed coupling from field \(j\) to field \(i\) through \(A_{ij}\), with boundary conditions built straight into the finite-difference stencil. An executable second-order Runge--Kutta (RK2) solver integrates this entire family with zero learned parameters. Alongside it, PX-DiT ingests the evaluated rates, the candidate RK2 prior and the observation history. Inside each block, directed graph exchange routes local imbalances along \(A_{ij}\) before spatial mixing couples distant regions within each field (\hyperref[fig:2]{Fig.~2a}). Because every field shares the same weights, relabelling fields, coefficients and graph indices permutes the output equivariantly, while zeroing a single entry of \(A_{ij}\) severs one coupling channel cleanly without disturbing local physics.

\begin{figure}[!htbp]\centering
\renewcommand{\thefigure}{\arabic{figure}}
\setcounter{figure}{1}
\includegraphics[width=\linewidth,height=.72\textheight,keepaspectratio]{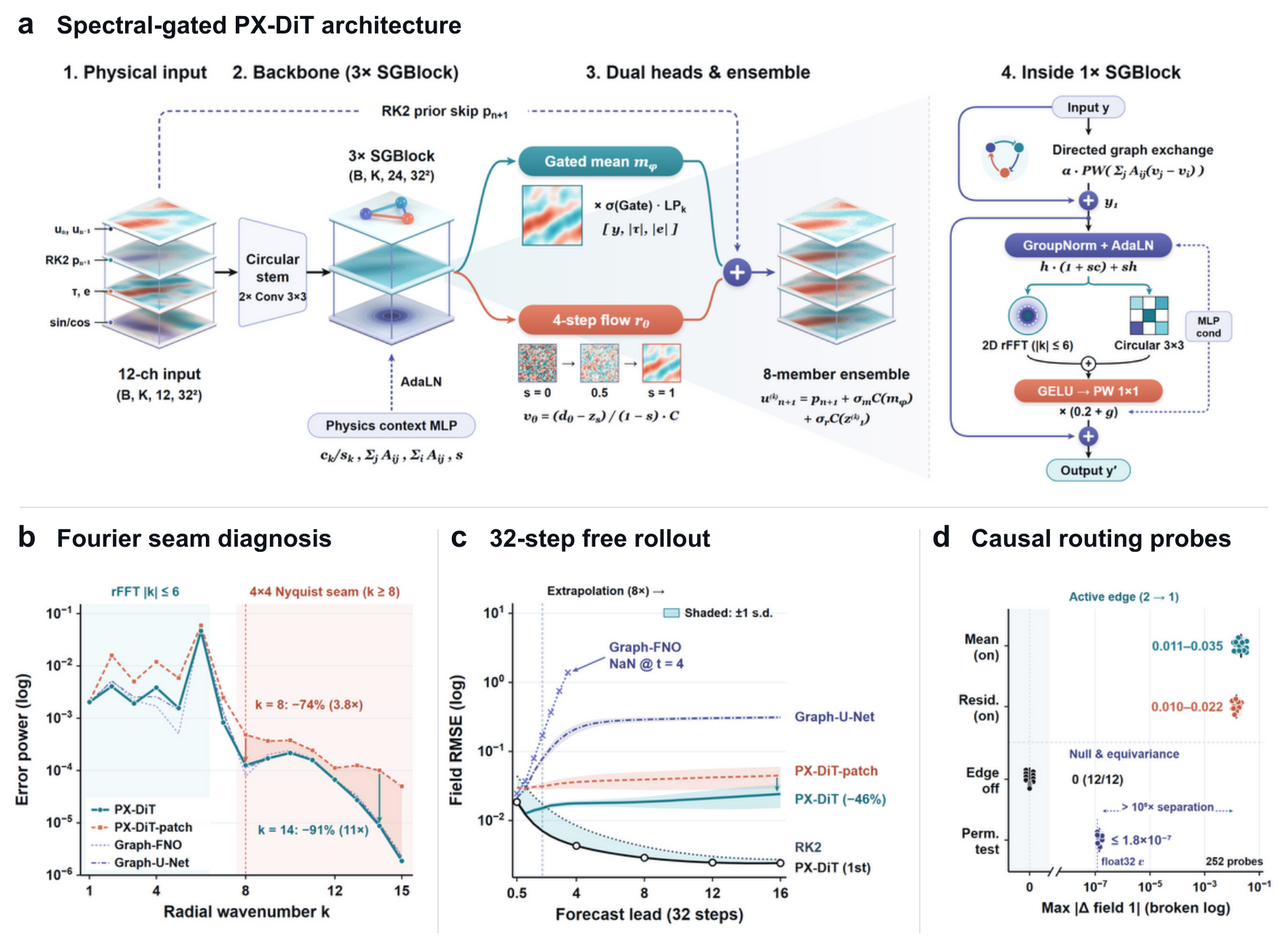}\caption{Spectral-gated PX-DiT architecture, Fourier seam diagnosis and 32-step rollout stability. a, Macro-to-micro architecture diagram of PhysCast's custom Physical-Exchange Diffusion Transformer (PX-DiT, 298k parameters). On the left, end-to-end physical tensor flow maps 12-channel inputs (history, RK2 prior, evaluated local and exchange rates, RK2\ensuremath{-}Euler truncation-error proxy and periodic sin/cos coordinates) through an overlapping circular stem, three stacked spectral--graph exchange blocks (3\ensuremath{\times} SGBlock), a solver-trust gated mean head with smooth Nyquist rolloff and a four-step clean-flow residual head added to \(p_{n+1}\) to produce an eight-member ensemble preserving exact per-field spatial-mean invariance under solver control. On the right, an expanded view of a single SGBlock details directed graph exchange, GroupNorm and AdaLN conditioning from the physics-context MLP, and parallel low-\(k\) 2D rFFT and circular 3\ensuremath{\times}3 spatial mixing. b, Lead-2 radial Fourier error power spectrum across six PDEs (five seeds \ensuremath{\times} 64 fresh origins): compared with the stride-4 patch ablation (PX-DiT-patch), spectral-gated PX-DiT suppresses block-Nyquist (\(k=8\)) seam power by 74\% (3.8-fold) and high-wavenumber (\(k=14\)--\(15\)) aliasing 11- to 25-fold. c, Unassimilated 32-step free rollout (24 fresh origins, lead 0.5 to 16.0): under every-step invocation Graph-FNO diverges to NaN by lead 4.0 and Graph-U-Net drifts 14.6-fold to 0.312, whereas PX-DiT cuts every-step drift nearly in half versus PX-DiT-patch (0.0448 to 0.0242) and first-step-only PX-DiT (0.00242) beats bare consistent RK2 (0.00273) through step 32 (\mbox{\href{PhysCast_Supplement_arXiv.pdf\#NoteS11}{Supplementary Note S11}}). d, Tier-A architectural routing probes (252 probes across three checkpoints \ensuremath{\times} four analytic inputs): perturbing patch 27 of field 2 shifts field 1 by 0.011--0.035 (mean) and 0.010--0.022 (residual) with the directed edge intact, drops to exact zero in all 12 combinations upon disconnection, and relabelling three fields alters members by at most \(1.79\times10^{-7}\).}\label{fig:2}\end{figure}

Before trusting a single forecast, we opened the frozen weights with 252 internal routing probes that bypass the numerical solver altogether (\hyperref[fig:2]{Fig.~2d}). Injecting a local perturbation into a single patch of sender field 2 right before the first graph exchange shifts receiver field 1 cleanly across both the mean and residual branches, whereas severing the directed edge from field 2 to field 1 drives all paired readouts to exact zero. Jointly permuting three coupled fields, their parameters, graph and noise alters the inverse-permuted output by at most \(1.8\times 10^{-7}\), and subtracting the spatial mean from both learned branches keeps every field average strictly under solver control. These probes certify architectural routing compliance. They do not by themselves guarantee local mass, momentum or energy conservation, nor do they imply causal discovery from data. Why the stride-4 patch ablation (PX-DiT-patch) breaks down spectrally and motivates spectral-gated PX-DiT (\hyperref[fig:2]{Fig.~2a--c}) is diagnosed below.

\needspace{5\baselineskip}

\phantomsection
\subsection*{Canonical equations and engineering archives define distinct validation regimes}
\addcontentsline{toc}{subsection}{Canonical equations and engineering archives define distinct validation regimes}

To test one frozen weight set across contrasting physical mechanisms under a single sensor geometry, we assembled a six-equation atlas on a periodic grid observed through noisy 4\ensuremath{\times}4 block averages: heat diffusion, linear advection, cubic reaction--diffusion, viscous Burgers, biharmonic damping and two-field exchange. Scoring against double-precision fourth-order Runge--Kutta (RK4) on the same spatial stencil cleanly isolates temporal integration error here, while spatial discretization and sub-grid closure gaps are audited separately on fine-to-coarse \(128^2\) Burgers, wave-tank and turbulent Navier--Stokes benchmarks below. Aggregate RMSE easily blurs whether a forecast missed wave height or arrival timing, two failures that carry very different engineering costs.\textsuperscript{\hyperlink{ref:20}{20}} Slicing horizontally across all six fields makes amplitude and phase errors visible in native coordinates (\hyperref[fig:3]{Fig.~3a}). In linear advection, interpolated RK2 hits the peak position yet shaves off roughly a quarter of its height, whereas PX-DiT lifts the crest back to the reference almost completely. In biharmonic diffusion, both forecasts trail the reference peak by a single grid cell, leaving an unmistakable dipole in the signed error map. \mbox{\href{PhysCast_Supplement_arXiv.pdf\#fig:S10}{Supplementary Fig.~S10}} overlays observation-consistent two-frame RK2 on the exact same transect, foreshadowing the initialization reversal that follows.

\begin{figure}[!htbp]\centering
\renewcommand{\thefigure}{\arabic{figure}}
\setcounter{figure}{2}
\includegraphics[width=\linewidth,height=.72\textheight,keepaspectratio]{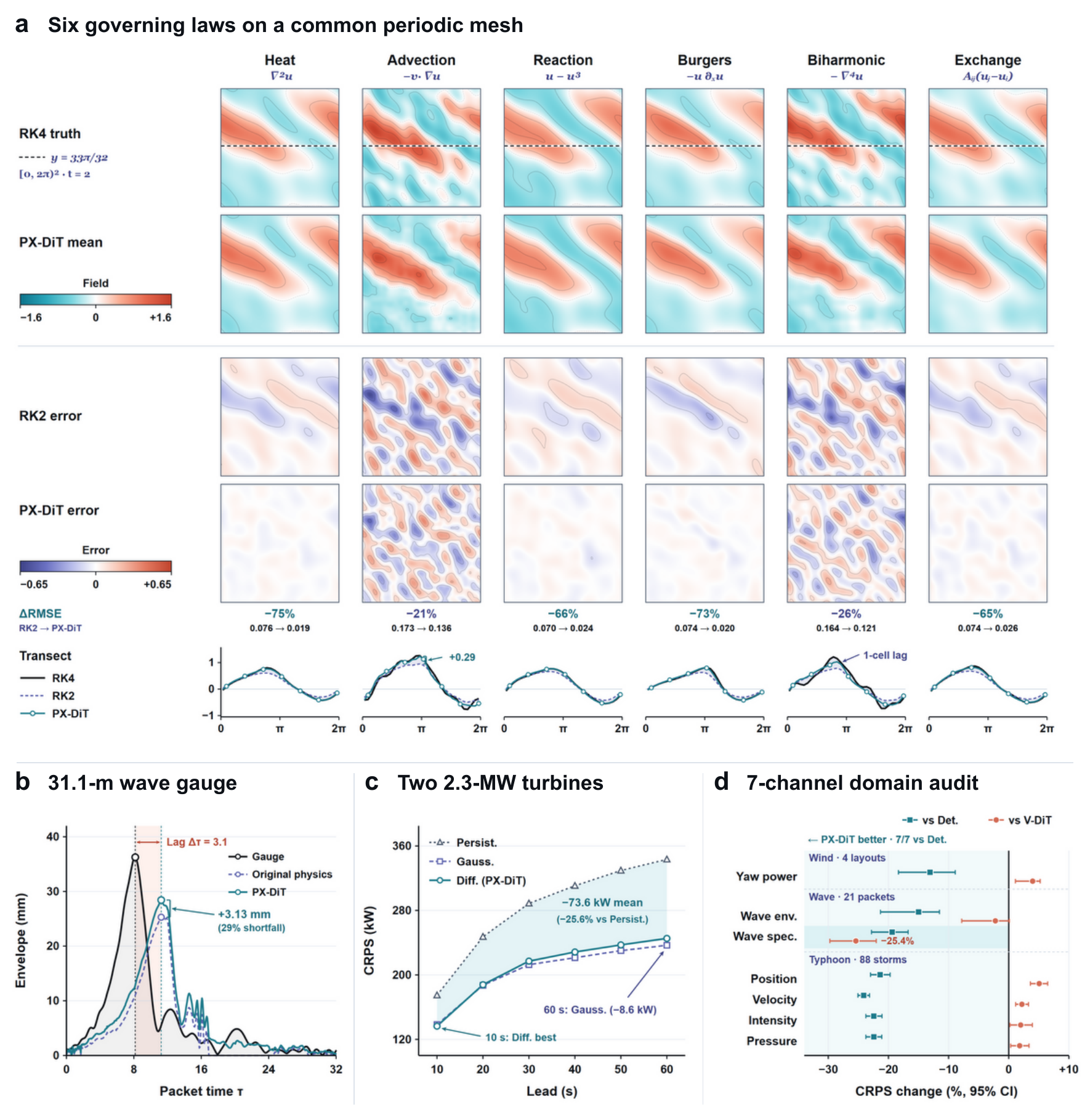}\caption{Six governing laws and three real-world engineering audits on comparable axes. a, Lead-2 spatial atlas across six canonical PDEs on periodic \([0, 2\pi)^2\): RK4 reference, PX-DiT eight-member mean and signed errors of RK2 and PX-DiT (forecast minus reference, field limits \ensuremath{\pm}1.6, error limits \ensuremath{\pm}0.65). Dashed transects at \(y = \frac{33\pi}{32}\) map to the 32-cell profiles below, highlighting amplitude recovery in linear advection (0.948 to 1.240 versus reference 1.262) and a shared one-cell phase shift in biharmonic diffusion (prespecified origin 25112531, checkpoint 111, native interpolation). b, 31.1-m laboratory wave-gauge envelope comparing the original physical model and wave-trained PX-DiT, separating crest recovery (+3.13 mm toward 36.25 mm) from uncorrected arrival lag (8.17 versus 11.25). c, Hill of Towie 2.3-MW turbine power CRPS across 10--60 s leads showing a 73.6 kW mean gain over persistence and a lead-dependent crossover between diffusion and Gaussian ensembles. d, Paired CRPS percentage changes across seven physical channels covering four yaw-steered wind-farm layouts, 21 held-out wave packets and 88 Western Pacific typhoons (negative favours PX-DiT).}\label{fig:3}\end{figure}

Real-world instruments flip the observation problem from spatial snapshots to point time series. \hyperref[fig:3]{Figure~3b--d} audits domain-trained models passively on three public engineering archives in native physical units, kept strictly distinct from our controlled numerical counterfactuals. At the 31.1-m Marseille wave-flume gauge (\hyperref[fig:3]{Fig.~3b}), wave-trained PX-DiT recovers nearly a third of the crest-height shortfall left by the original physical model, though both predictions still arrive late.\textsuperscript{\hyperlink{ref:21}{21}--\hyperlink{ref:23}{23}} At the Hill of Towie wind farm (\hyperref[fig:3]{Fig.~3c}), predicting active power for two 2.3-MW turbines from 60 s of SCADA history cuts continuous ranked probability score (CRPS) by more than 70 kW below persistence, with increment diffusion edging ahead at 10 s before a Gaussian ensemble overtakes it at 60 s.\textsuperscript{\hyperlink{ref:24}{24}} Across seven physical channels spanning wake-steering layouts (motivated by utility-scale field campaigns\textsuperscript{\hyperlink{ref:25}{25}}), held-out wave packets and 88 Western Pacific typhoons (\hyperref[fig:3]{Fig.~3d}), domain PX-DiT reduces CRPS by 13\%--24\% relative to a deterministic transformer on every channel and beats velocity-output diffusion (V-DiT) by 25\% on wave spectra, while V-DiT retains a modest 2\%--5\% edge on yaw power and typhoon tracks.\textsuperscript{\hyperlink{ref:26}{26},\hyperlink{ref:27}{27}} Full channel-level tables appear in \mbox{\href{PhysCast_Supplement_arXiv.pdf\#NoteS9}{Supplementary Note S9}}.

\needspace{5\baselineskip}

\phantomsection
\subsection*{Observation-consistent initialization reverses apparent neural gains}
\addcontentsline{toc}{subsection}{Observation-consistent initialization reverses apparent neural gains}

Many neural-PDE benchmarks treat coarse block averages as point values at block centres and linearly interpolate them onto the fine grid. That interpolated field looks smooth, yet it breaks the measurement operator: re-averaging it over the sensor blocks smooths the field a second time and systematically clips every crest. A neural corrector trained in that setting can post sweeping wins simply by restoring the clipped peaks. To see what survives once the numerical solver honours the measurements first, we crossed bare RK2 and frozen PX-DiT against block-centre interpolation and a measurement-consistent two-frame analysis across 24 origins, six equations and four leads. The consistent analysis lifts the earlier frame through the exact right inverse of block averaging, evolves it forward under the historical law and assimilates the latest innovation. Across those exact 24 origins, equations and leads, the apparent neural victory flips unanimously into defeat (Figs.~\hyperref[fig:4]{4a} and \hyperref[fig:7]{7c}). Under block-centre interpolation, frozen PX-DiT wins all 576 paired comparisons, whereas under two-frame consistent analysis it wins zero out of 576. Because these 576 entries reuse 24 origins across equations and leads, they document systematic initialization sensitivity inside this protocol rather than 576 independent physical systems. In heat diffusion at lead 2, consistent analysis alone cuts bare RK2 error fourfold, overtaking interpolated PX-DiT outright, whereas layering the frozen corrector on top pushes error back up more than threefold (\mbox{\href{PhysCast_Supplement_arXiv.pdf\#NoteS1}{Supplementary Note S1}}).

\begin{figure}[!htbp]\centering
\renewcommand{\thefigure}{\arabic{figure}}
\setcounter{figure}{3}
\includegraphics[width=\linewidth,height=.72\textheight,keepaspectratio]{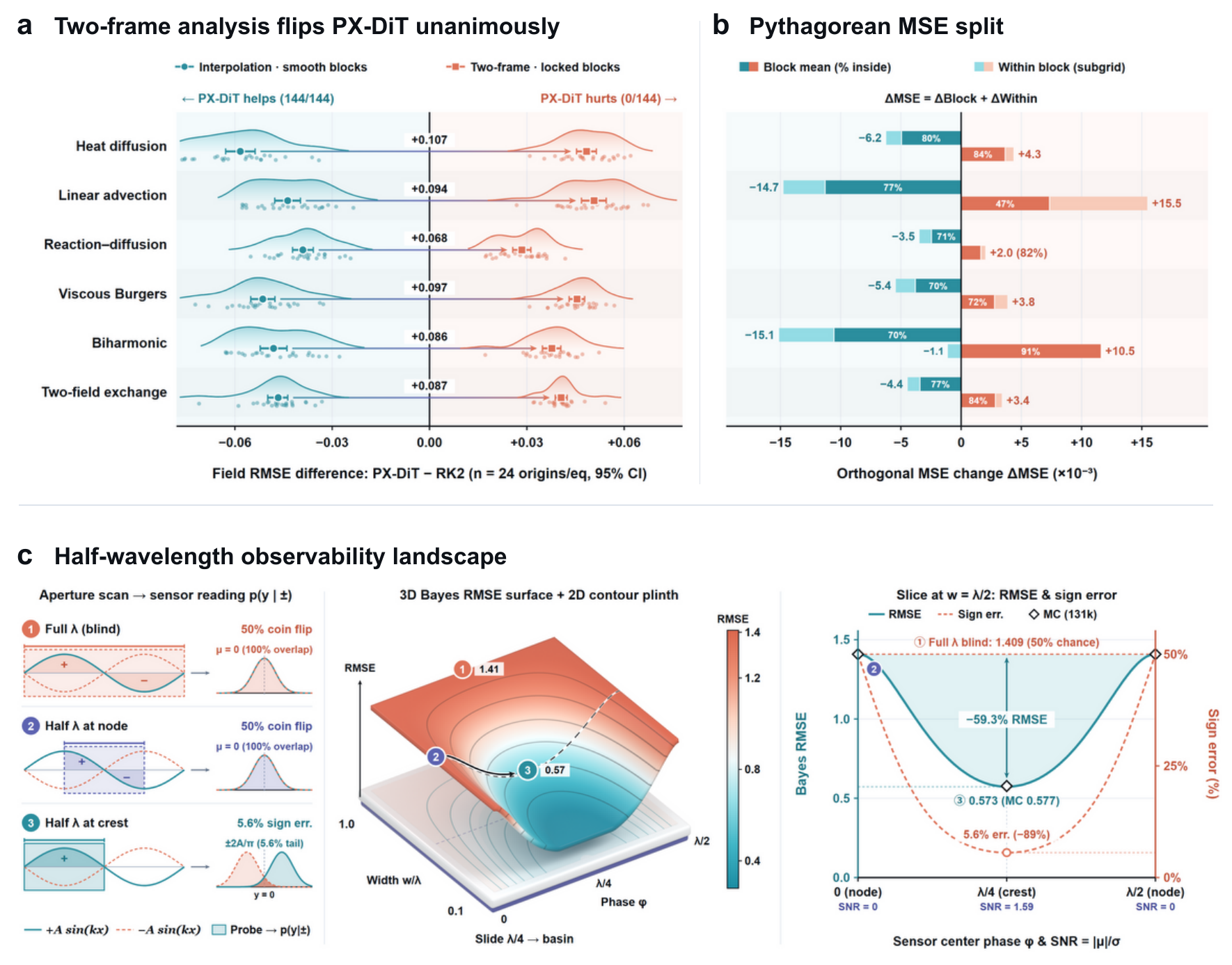}\caption{Initial reconstruction and sensor placement. a, Lead-2 field RMSE of frozen PX-DiT minus RK2 on six periodic equations, with the same 24 origins in each equation. Points show origins, and bars show the mean and its pointwise 95\% interval from 10,000 paired origin resamples. All 24 differences are negative under block-centre interpolation and positive under two-frame observation-consistent analysis for each equation. Fig. 7c extends this comparison to four leads, giving 576 paired scores from the same 24 origins. b, The change in squared field error separates into block-mean and within-block contributions (\(\times10^{-3}\)). c, For a tracer of unknown sign (\(\pm A\sin kx\), \(k=8\), noise standard deviation 0.4), moving a half-wavelength sensor from a zero crossing to a crest reduces Bayes response RMSE from 1.409 to 0.573. Diamonds denote estimates from 131,072 simulated draws (\mbox{\href{PhysCast_Supplement_arXiv.pdf\#NoteS1}{Supplementary Note S1}}).}\label{fig:4}\end{figure}

This clean reversal exposes how measurement-inconsistent baselines manufacture inflated neural margins.\textsuperscript{\hyperlink{ref:14}{14}} Against single-frame interpolation, frozen PX-DiT enjoyed two silent advantages: an extra earlier frame and pre-clipped baseline peaks. Once two-frame analysis hands both back to the solver, the frozen corrector keeps firing the aggressive peak boost it learned on clipped inputs and overshoots an already faithful state. Decomposing squared error orthogonally across the disjoint 4\ensuremath{\times}4 sensor blocks separates visible block-mean bias from unresolved within-block variance (\hyperref[fig:4]{Fig.~4b}). Even when initial block averages match the sensors exactly, advection and exchange carry unresolved sub-block structure across block walls and feed it back into later readings. Frozen reversal proves severe initialization sensitivity rather than ruling out learned physics, and matched five-seed retraining below separates interpolation repair from covariate shift directly.

\needspace{5\baselineskip}

\phantomsection
\subsection*{Crossed law swaps separate physical propagation from learned correction}
\addcontentsline{toc}{subsection}{Crossed law swaps separate physical propagation from learned correction}

To separate numerical equation execution from learned conditioning, we forked a coupled two-field system under two sharp interventions: reversing transport velocity in both fields, and severing the directed coupling edge from field 2 to field 1. Independent RK4 integrations under the continued (O) and intervened (N) laws define the reference response, while every forecasting arm starts from the identical pre-fork sensor record and shared noise so pre-fork bias cancels identically. Crossing old and new laws across five arms (OO, ON, NO, NN and bare RK2) slices response error into three transparent layers (\hyperref[fig:5]{Fig.~5a}). Updating only the neural corrector while holding the solver on the old law (OO to ON) barely dents the error, whereas switching the solver (OO to NO) drops response error by roughly 90\% in a single cliff. Moving from NO to NN updates the entire first-step corrector pathway (candidate prior, live rates and law conditioning) and flips sign with the initial reconstruction (\hyperref[fig:5]{Fig.~5b}). Under interpolation, updating the corrector improves nearly every origin and pushes NN threefold ahead of bare RK2. Under two-frame consistent analysis on the identical origins, that margin evaporates and bare consistent RK2 outperforms NN by more than threefold (full counts and intervals in \mbox{\href{PhysCast_Supplement_arXiv.pdf\#NoteS2}{Supplementary Note S2}}). What looks like pure neural law-switching is thus tightly entangled with how the state is reconstructed at the fork.

\begin{figure}[!htbp]\centering
\renewcommand{\thefigure}{\arabic{figure}}
\setcounter{figure}{4}
\includegraphics[width=\linewidth,height=.72\textheight,keepaspectratio]{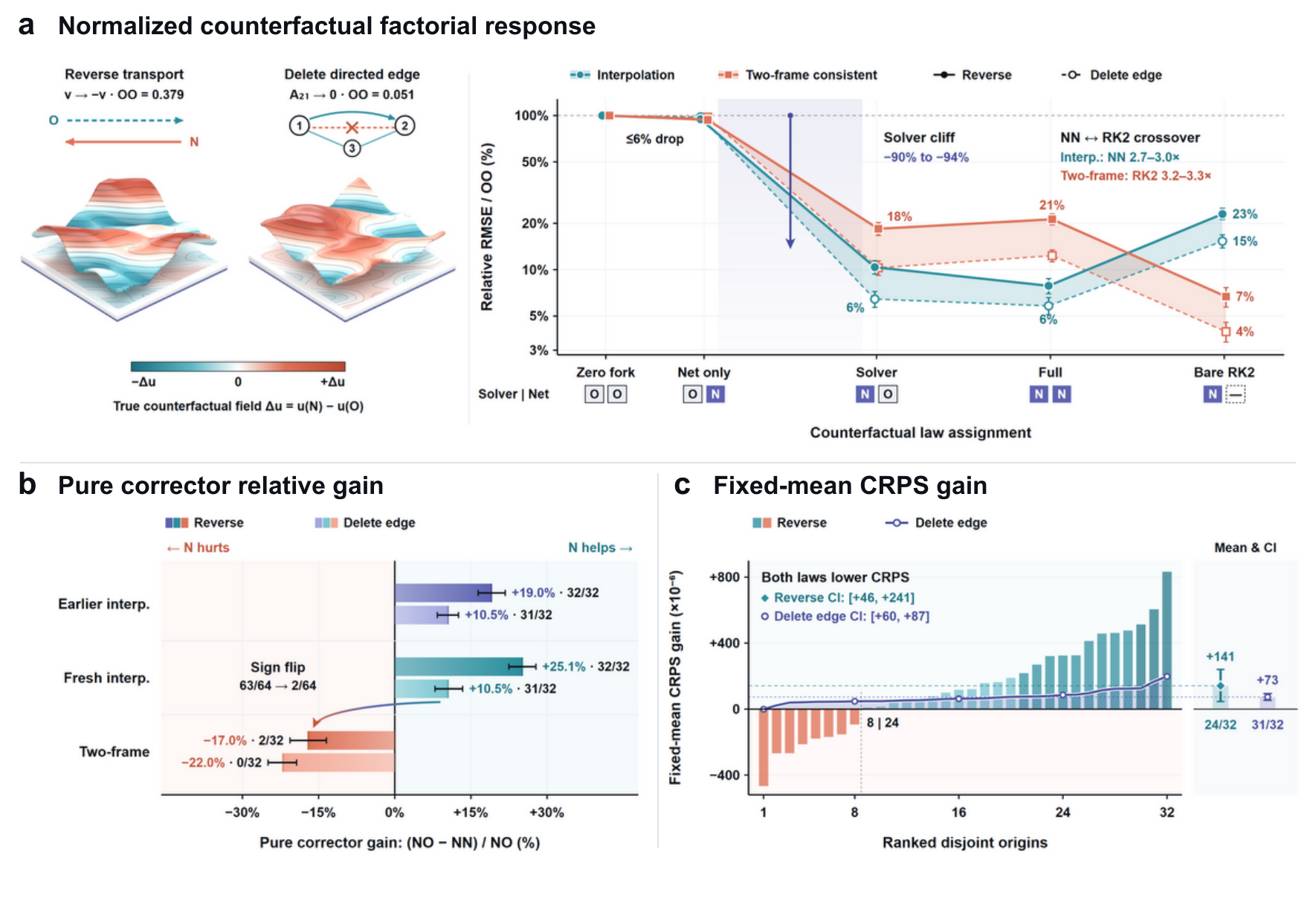}\caption{Assigning the future law to the solver and corrector. a, Normalized counterfactual factorial response at lead 2 across 32 origins for transport reversal (OO = 0.379) and directed-edge deletion (OO = 0.051), paired with three-dimensional reliefs of the true counterfactual field \(\Delta u = u(N) - u(O)\) (left). OO, ON, NO and NN specify the old (O) or new (N) law for the solver and corrector, respectively, and bare RK2 executes the new law alone. Updating only the corrector (ON) cuts error by at most 6\%, switching the solver (NO) produces a 90\%--94\% drop, and the NN-versus-RK2 ranking reverses between interpolation (teal, NN better by 2.7--3.0-fold) and two-frame consistent analysis (coral, RK2 better by 3.2--3.3-fold). b, Pure corrector relative gain, \((\mathrm{NO}-\mathrm{NN})/\mathrm{NO}\) (\%), with the solver already switched, across earlier interpolation, fresh interpolation and fresh two-frame analysis: positive values favour supplying the new law to the corrector, flipping from 63/64 positive origins under fresh interpolation (+25.1\% reversal, +10.5\% deletion) to 2/64 under two-frame analysis (\ensuremath{-}17.0\% and \ensuremath{-}22.0\%). c, Fixed-mean lead-0.5 marginal CRPS gain (\(\times10^{-6}\)) across 32 ranked disjoint origins when only the residual diffusion branch receives the new law after locking cellwise ensemble means, lowering CRPS at 24/32 origins for reversal (mean +141, 95\% CI [+46, +241]) and 31/32 for deletion (mean +73, 95\% CI [+60, +87], \mbox{\href{PhysCast_Supplement_arXiv.pdf\#NoteS2}{Supplementary Note S2}}).}\label{fig:5}\end{figure}

A disjoint cohort of 32 origins asks whether the residual diffusion branch still carries law-dependent distributional information once the deterministic forecast mean is locked (\hyperref[fig:5]{Fig.~5c}). Holding both solver and mean corrector on the new law, swapping only the residual branch's equation input and recentering both ensembles onto the exact same cellwise mean lowers lead-0.5 marginal CRPS on three-quarters of reversal origins and nearly all edge-deletion origins. Shuffling the condition degrades covariance accuracy and CRPS similarly in an analytic linear-Gaussian control (\mbox{\href{PhysCast_Supplement_arXiv.pdf\#NoteS2}{Supplementary Note S2}}). Together, these tests confirm a genuine law-dependent distributional signal in the audited regimes without claiming full posterior calibration.

\needspace{5\baselineskip}

\phantomsection
\subsection*{Transfer, scaling and rollout expose false self-consistency and drift}
\addcontentsline{toc}{subsection}{Transfer, scaling and rollout expose false self-consistency and drift}

Reusing a single trained model across unseen operators, boundary conditions and coupling graphs is a central promise of equation-conditioned architectures. On the 960-case P3 benchmark, frozen PX-DiT lowers RMSE by 34\%--50\% relative to the interpolated RK2 prior across every withheld split (\hyperref[fig:6]{Fig.~6a,b}), and 16 disjoint target support cases yield modest further gains before saturating (\hyperref[fig:6]{Fig.~6c}). Even within this family, however, architectural ceilings stay visible: FNO with Gaussian residuals and component-exchange flows still achieve lower all-lead mean error on every split (\mbox{\href{PhysCast_Supplement_arXiv.pdf\#NoteS3}{Supplementary Note S3}}). A far more dangerous failure appears when the governing law is unknown and must be inferred from noisy pre-fork data by integral regression.\textsuperscript{\hyperlink{ref:28}{28}--\hyperlink{ref:30}{30}} Passing the true law, the inferred law and a deliberately misspecified law through the exact same predictor at lead 8 uncovers a false self-consistency trap (\hyperref[fig:6]{Fig.~6d}). Relative to the true law, the inferred law inflates forecast RMSE nearly eightfold and the wrong law inflates it more than twentyfold. Yet judged solely by how smoothly the trajectory obeys its own declared equation, the wrong-law forecast actually looks cleaner than the true-law forecast, even as its defect against the real physics explodes 28.5-fold (\mbox{\href{PhysCast_Supplement_arXiv.pdf\#NoteS5}{Supplementary Note S5}}). Across six PDEs, 26 structured misspecifications and four model architectures, wrong laws appeared more internally self-consistent than truth in roughly half of all pairs (\mbox{\href{PhysCast_Supplement_arXiv.pdf\#NoteS10}{Supplementary Note S10}}). Internal equation residuals alone can never certify that a model is tracking the real world.

\begin{figure}[!htbp]\centering
\renewcommand{\thefigure}{\arabic{figure}}
\setcounter{figure}{5}
\includegraphics[width=\linewidth,height=.72\textheight,keepaspectratio]{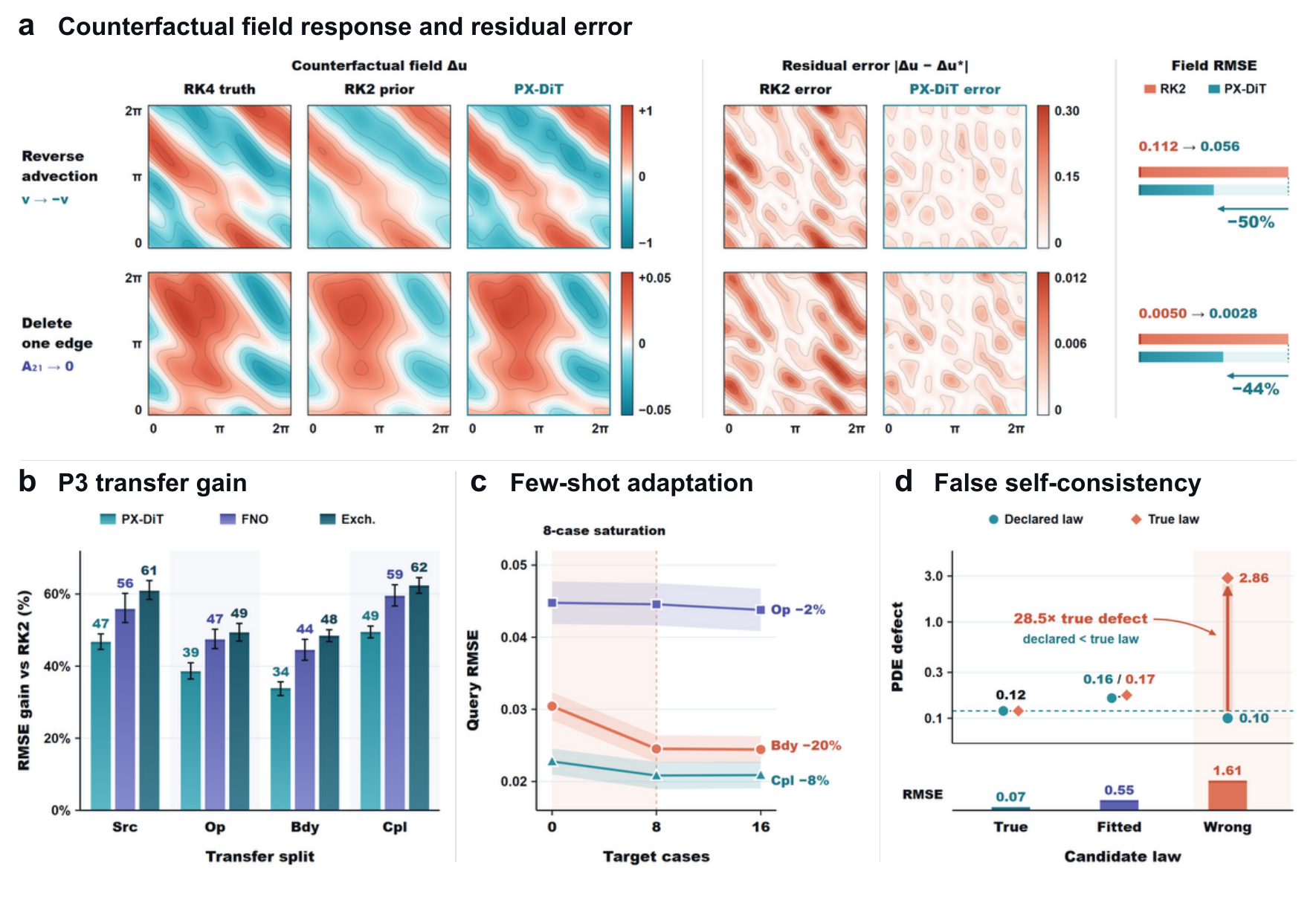}\caption{Single-origin counterfactual fields, 960-case P3 transfer and the false self-consistency trap. a, Field-1 counterfactual response (switched minus continued law) at lead 2 for the prespecified first origin and checkpoint 111, comparing independent RK4 reference \(\Delta u^\star\), shared RK2 numerical prior, first-step PX-DiT and absolute residual error maps \(|\Delta u - \Delta u^\star|\) under advection reversal (limits \ensuremath{\pm}1.0; error cut 50\% from 0.072 to 0.036) and edge deletion (limits \ensuremath{\pm}0.05; error cut 44\% from 0.0052 to 0.0029). b, All-lead RMSE reduction relative to the common RK2 prior across source and withheld operator, boundary and coupling splits (48 queries per split), where FNO with Gaussian residuals and component-exchange flows achieve lower all-lead mean error than PX-DiT. c, Few-shot target adaptation of PX-DiT using 0, 8 and 16 disjoint support cases showing 8-case saturation (\mbox{\href{PhysCast_Supplement_arXiv.pdf\#NoteS3}{Supplementary Note S3}}). d, Upstream law-identification audit at lead 8 in the operator-holdout split: passing true, fitted and deliberately wrong laws through the same predictor reveals that a wrong-law trajectory attains a smaller self-consistent defect under its declared equation (0.100) than a true-law forecast (0.119), even while its true-law defect explodes 28.5-fold (2.862) and field RMSE rises 22.5-fold (0.071 to 1.608, bottom strip; \mbox{\href{PhysCast_Supplement_arXiv.pdf\#NoteS5}{Supplementary Note S5}}).}\label{fig:6}\end{figure}

Because per-state PX-DiT shares identical weights across fields, one frozen checkpoint also transfers unchanged to two-, four-, six- and eight-field coupling graphs. Across 288 held-out origins at lead 4, frozen PX-DiT beats both interpolated RK2 and adapted FNO at every graph size, cutting error by up to 58\% on eight-field systems (\hyperref[fig:7]{Fig.~7a}). Because operator composition also shifts as fields are added, this confirms structural scalability across graph sizes rather than proving that larger systems are intrinsically easier. Scaling cleanly in space, however, buys no immunity against drift in time (\hyperref[fig:7]{Fig.~7b}). Over 32 unassimilated steps, applying adapted PX-DiT once on step 1 holds below both RK2 and FNO all the way to lead 16, whereas reapplying the same corrector at every step destabilizes every single origin and inflates terminal error more than twentyfold while bare RK2 remains steady.\textsuperscript{\hyperlink{ref:31}{31},\hyperlink{ref:32}{32}} Periodic assimilation recovers most of that lost accuracy (\mbox{\href{PhysCast_Supplement_arXiv.pdf\#NoteS4}{Supplementary Note S4}}). Placing this rollout drift right beside the unanimous interpolation-versus-consistent crossover (\hyperref[fig:7]{Fig.~7c}) sharpens two decisive questions: how much learned skill survives matched training on consistent inputs, and what internal flaws inside PX-DiT caused both its consistent-regime lag and its multi-step instability?

\begin{figure}[!htbp]\centering
\renewcommand{\thefigure}{\arabic{figure}}
\setcounter{figure}{6}
\includegraphics[width=\linewidth,height=.72\textheight,keepaspectratio]{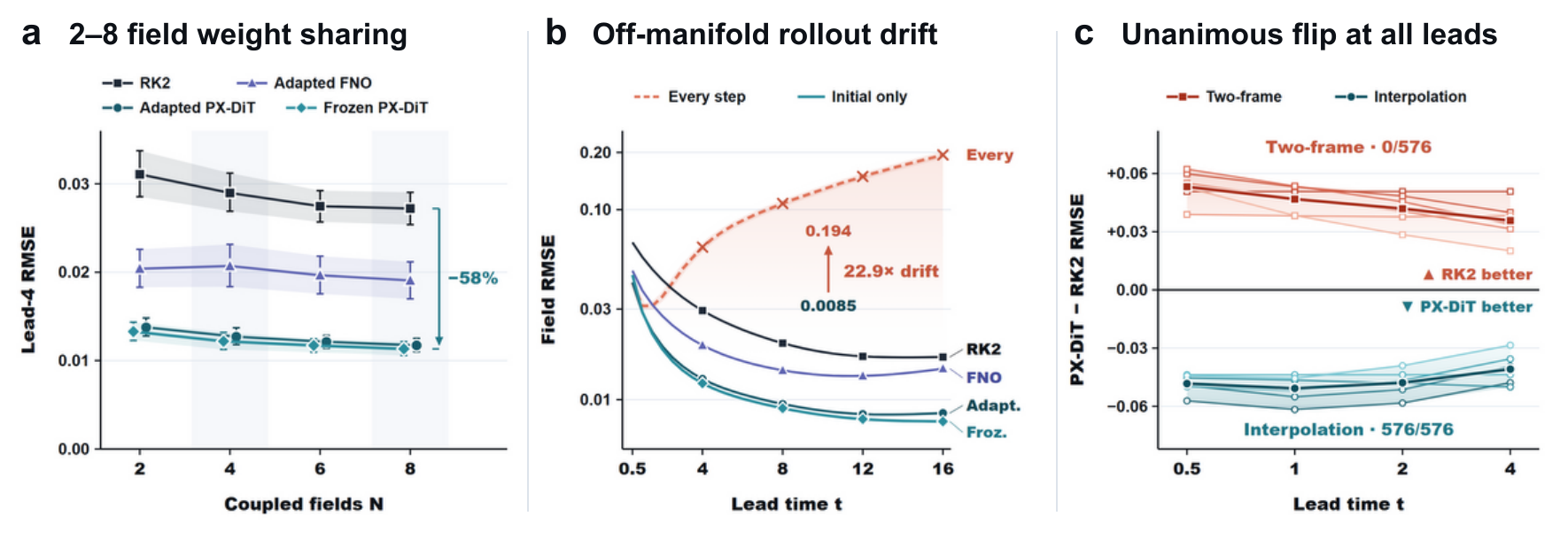}\caption{Shared weights across system sizes and forecasts across lead times. a, Field RMSE at lead 4 for two, four, six and eight coupled fields, with 72 query origins per size. Bars give 95\% intervals from 5,000 origin resamples. Operator composition also changes with system size. b, Free rollout for 32 steps from 24 origins with no further measurements. Applying PX-DiT at every step inflates lead-16 field RMSE 22.9-fold over first-step-only correction (0.194 versus 0.0085, \mbox{\href{PhysCast_Supplement_arXiv.pdf\#NoteS4}{Supplementary Note S4}}). c, PX-DiT minus RK2 field RMSE at leads 0.5, 1, 2 and 4 across six periodic equations (coloured individually with bold family mean). The same 24 origins contribute all 576 comparisons: the frozen corrector lowers error in every interpolated case (576/576) and raises it in every two-frame case (0/576, \mbox{\href{PhysCast_Supplement_arXiv.pdf\#NoteS1}{Supplementary Note S1}}).}\label{fig:7}\end{figure}

\needspace{5\baselineskip}
\phantomsection
\subsection*{Matched retraining and spectral diagnosis isolate learned capability}
\addcontentsline{toc}{subsection}{Matched retraining and spectral diagnosis isolate learned capability}

To disentangle interpolation repair from train--test covariate shift, we trained four five-seed cohorts of PX-DiT from scratch on interpolation, two-frame consistent analysis, mixed reconstruction and seven-frame 4D-Var, then crossed all four trained models against all four test analyses on 64 disjoint origins (\hyperref[fig:8]{Fig.~8a,b} and \mbox{\href{PhysCast_Supplement_arXiv.pdf\#NoteS10}{Supplementary Note S10}}). Covariate shift is real, yet matching training and testing on consistent analysis strips away 89\% of the solver-relative gain. Across the six PDEs at lead 2, upgrading bare RK2 from interpolation to consistent analysis nearly cuts RMSE in half (from 0.105 to 0.055). Matched retraining turns the frozen overshoot back into a genuine improvement, trimming RMSE further to 0.052, yet that residual gain is just 11\% of the headline margin seen under clipped interpolation. At matched parameter counts (\textasciitilde{}260k) on consistent inputs, Graph-FNO and Graph-U-Net outperform the stride-4 patch ablation (PX-DiT-patch) on all six equations, while solver-free DeepONet and Pure-DiT lag hybrid models by more than twofold. Meanwhile, a seven-frame 32-member ensemble Kalman filter (EnKF)\textsuperscript{\hyperlink{ref:33}{33}} beats seven-frame 4D-Var on five of six equations (complete five-decimal tables in \mbox{\href{PhysCast_Supplement_arXiv.pdf\#NoteS10}{Supplementary Note S10}}).

\begin{figure}[!htbp]\centering
\renewcommand{\thefigure}{\arabic{figure}}
\setcounter{figure}{7}
\includegraphics[width=\linewidth,height=.72\textheight,keepaspectratio]{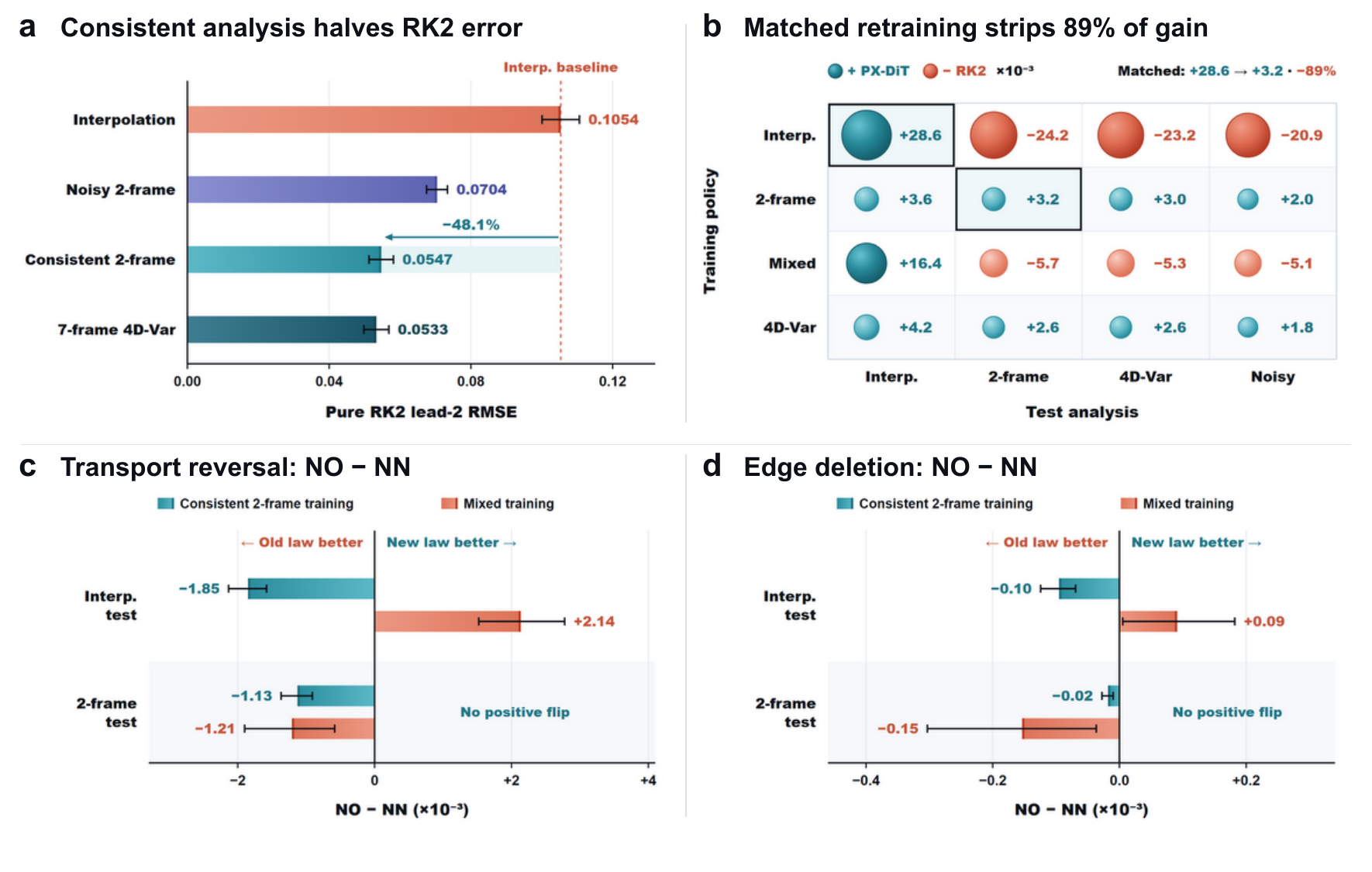}\caption{Reconstruction, retraining and the response to a changed law at lead 2. a, RK2 field RMSE for four initial analyses, showing 48.1\% error reduction from interpolation to two-frame analysis. b, Proportional radial-disc matrix of RK2 minus corrected field RMSE (multiplied by 1,000) across training policies and test analyses, where disc area and colour encode magnitude (teal positive, coral negative) and matched two-frame retraining lowers the apparent gain by 89\% (+28.6 to +3.2). The six equations are weighted equally. c,d, Response RMSE with the old corrector law minus that with the new corrector law (NO minus NN), multiplied by 1,000, for transport reversal and directed-edge deletion. Each cohort has 64 origins. Field tests and forks have disjoint origins. The learned arms use five training seeds. Bars show pointwise 95\% intervals from 10,000 paired resamples of origins and, where applicable, training seeds.}\label{fig:8}\end{figure}

Radial Fourier spectra of PX-DiT-patch pinpoint the exact three structural flaws behind both its consistent-regime lag and its 32-step drift (\hyperref[fig:2]{Fig.~2b,c} and \mbox{\href{PhysCast_Supplement_arXiv.pdf\#NoteS11}{Supplementary Note S11}}). First, discontinuous linear coordinates broke periodic translation symmetry at domain edges. Second, non-overlapping stride-4 patches etched sharp 4\ensuremath{\times}4 grid seams directly at the block-Nyquist wavenumber \(k=8\) and aliased spurious power into the highest modes. Third, numerical tendencies entered the network without any scale cue telling it where local truncation error was actually large. Repairing all three flaws yields the unified spectral-gated PX-DiT (298k parameters, \hyperref[fig:2]{Fig.~2a}), which pairs periodic trigonometric coordinates, an explicit RK2-minus-Euler local error proxy, circular overlapping convolutions, low-wavenumber 2D FFT mixing inside directed graph blocks, a solver-trust gate \(\gamma\) with smooth Nyquist rolloff and two-step unrolled consistency training. Across five independent seeds on 64 consistent origins, spectral-gated PX-DiT cuts six-equation lead-2 RMSE by 23.9\% below PX-DiT-patch (from 0.0401 to 0.0305, \hyperref[fig:1]{Fig.~1c}), ranking first overall ahead of Graph-FNO and Graph-U-Net while knocking down \(k=8\) seam power nearly fourfold and high-wavenumber aliasing by more than an order of magnitude (\hyperref[fig:2]{Fig.~2b}). The sharpest separation opens in 32-step free rollout (\hyperref[fig:2]{Fig.~2c}): under every-step invocation, Graph-FNO blows up to NaN by lead 4 and Graph-U-Net drifts nearly fifteenfold, whereas PX-DiT halves terminal drift relative to PX-DiT-patch with zero NaNs, and first-step-only PX-DiT stays below bare consistent RK2 through lead 16.

Consistent forks also uncover a clear trade-off between single-step law sensitivity and multi-step stability. On single-scale periodic PDEs, spectral-gated PX-DiT boosts total fork gain over RK2 by more than 50\% and nudges the reversal NO-minus-NN estimate back into positive territory (\hyperref[fig:8]{Fig.~8c,d} and \mbox{\href{PhysCast_Supplement_arXiv.pdf\#NoteS11}{Supplementary Note S11}}). Once genuine unresolved sub-grid physics enters multiscale or non-periodic flows, learned law conditioning turns decisively positive. Across fine-to-coarse \(128^2\to 32^2\) Burgers walls, NO minus NN remains positive until measurement noise drowns the signal. In a non-periodic shallow-water wave tank stepping wavemaker frequency from 0.50 to 0.85 Hz, updating a ridge corrector alongside the switched solver slashes response RMSE more than fourfold (from 0.762 to 0.172 mm). And in aeroelastic FAST.Farm simulations whose pre-fork channels match byte for byte, a 20\ensuremath{^\circ} yaw lifts downstream turbine power by over 300 kW even as total farm output over the final 40 s dips slightly (\mbox{\href{PhysCast_Supplement_arXiv.pdf\#NoteS10}{Supplementary Note S10}}).

\needspace{5\baselineskip}

\phantomsection
\subsection*{Unresolved physics marks the limit of classical assimilation}
\addcontentsline{toc}{subsection}{Unresolved physics marks the limit of classical assimilation}

Four stress tests in \hyperref[fig:9]{Fig.~9} map structural boundaries that scaling up network size alone cannot cross (\mbox{\href{PhysCast_Supplement_arXiv.pdf\#NoteS11}{Supplementary Note S11}}). First, cranking up PDE-residual regularization deepens the false self-consistency trap instead of curing it. Earlier work traced physics-informed training pathologies to stiff optimization under known equations.\textsuperscript{\hyperlink{ref:34}{34}} Sweeping the residual penalty weight \(\lambda_{\mathrm{phys}}\) from 0 to 1.50 under misspecified laws uncovers an epistemic failure instead (\hyperref[fig:9]{Fig.~9a}). Heavier penalties polish both hybrid PX-DiT and parameter-matched Pure-DiT into smoother obedience to the wrong equation while leaving true forecast error exposed, pushing hybrid PX-DiT's wrong-law illusion ratio from 2.19\ensuremath{\times} up to 2.60\ensuremath{\times}. Only external observations break that spell: withheld future checkerboard sensors pick out the true law in over 93\% of PX-DiT pairs and nearly 100\% of Pure-DiT pairs, whereas uncalibrated absolute noise thresholds misfire almost constantly until anchored to historical bias (Supplementary Notes \mbox{\href{PhysCast_Supplement_arXiv.pdf\#NoteS10}{S10}} and \mbox{\href{PhysCast_Supplement_arXiv.pdf\#NoteS11}{S11}}).

As unresolved nonlinear physics intensifies, classical assimilation and learned closure divide the error landscape along a crisp phase boundary (\hyperref[fig:9]{Fig.~9b}), explaining quantitatively why hybrid dynamical cores\textsuperscript{\hyperlink{ref:5}{5},\hyperlink{ref:6}{6}} earn their keep. Sweeping an unmodelled, law-coupled nonlinear closure of strength \(\alpha \in [0, 2]\) unseen by coarse RK2 and strong-constraint 4D-Var triggers two clean crossovers. When the governing equation is exact (\(\alpha = 0\)), seven-frame 4D-Var cuts endpoint RMSE nearly threefold below interpolation and comfortably beats Pure-DiT. Once unresolved physics reaches \(\alpha \ge 1.0\), forcing an incomplete model through seven past frames triggers assimilation collapse, dragging 4D-Var below naive interpolation. Coupling 4D-Var with learned closure (4D-Var + PX-DiT) rides the lower error envelope across the entire sweep, tripling its margin over bare 4D-Var while its pure law-switch gain (NO minus NN) climbs 4.5-fold. The exact same division of labour emerges in nonlinear fluid turbulence (\hyperref[fig:9]{Fig.~9c}). Coarse-graining dealiased \(128^2\) two-dimensional Navier--Stokes turbulence onto a \(32^2\) solver stripped of fine eddies, flipping shear-jet forcing orthogonally at \(t=0\) excites a vigorous vorticity response. Two-frame consistent assimilation nearly halves coarse-solver error, updating the neural corrector alone fails outright, and pairing the switched coarse solver with a learned sub-grid corrector trims response RMSE by a further 9.1\% with a strictly positive pure law-switch gain.

Finally, boundary-condition shifts\textsuperscript{\hyperlink{ref:17}{17}} and an 11-seed routing-replacement audit\textsuperscript{\hyperlink{ref:18}{18}} draw a bright line between structural generalization and nominal accuracy (\mbox{\href{PhysCast_Supplement_arXiv.pdf\#fig:S11}{Supplementary Fig.~S11}} and \mbox{\href{PhysCast_Supplement_arXiv.pdf\#NoteS11}{Supplementary Note S11}}). Trained only on periodic, zero-Neumann and zero-Dirichlet walls, solver-free Pure-DiT edges past PX-DiT in-distribution yet stumbles on unseen walls, echoing boundary-indexed operator behaviour.\textsuperscript{\hyperlink{ref:17}{17}} Keeping boundary stencils explicit inside the solver lets hybrid PX-DiT preserve 9\%--17\% gains across unseen Robin, inhomogeneous and mixed-face walls, while a DiTS-inspired dual-stream check\textsuperscript{\hyperlink{ref:19}{19}} confirms that explicit boundary execution outweighs input wiring. The 11-seed three-field audit delivers an equally sharp warning: a soft learned-routing network matches explicit-graph PX-DiT in nominal RMSE and wins all 11 seeds on edge-cut forks, yet collapses under mechanistic falsification. Its learned weights align only weakly with the true graph, cutting the physical edge fails to silence its internal channel, and zeroing the router altogether actually nudges RMSE slightly lower, confirming that strong predictive scores never certify a claimed internal mechanism.\textsuperscript{\hyperlink{ref:18}{18}}

\begin{figure}[!htbp]\centering
\renewcommand{\thefigure}{\arabic{figure}}
\setcounter{figure}{8}
\includegraphics[width=\linewidth,height=.72\textheight,keepaspectratio]{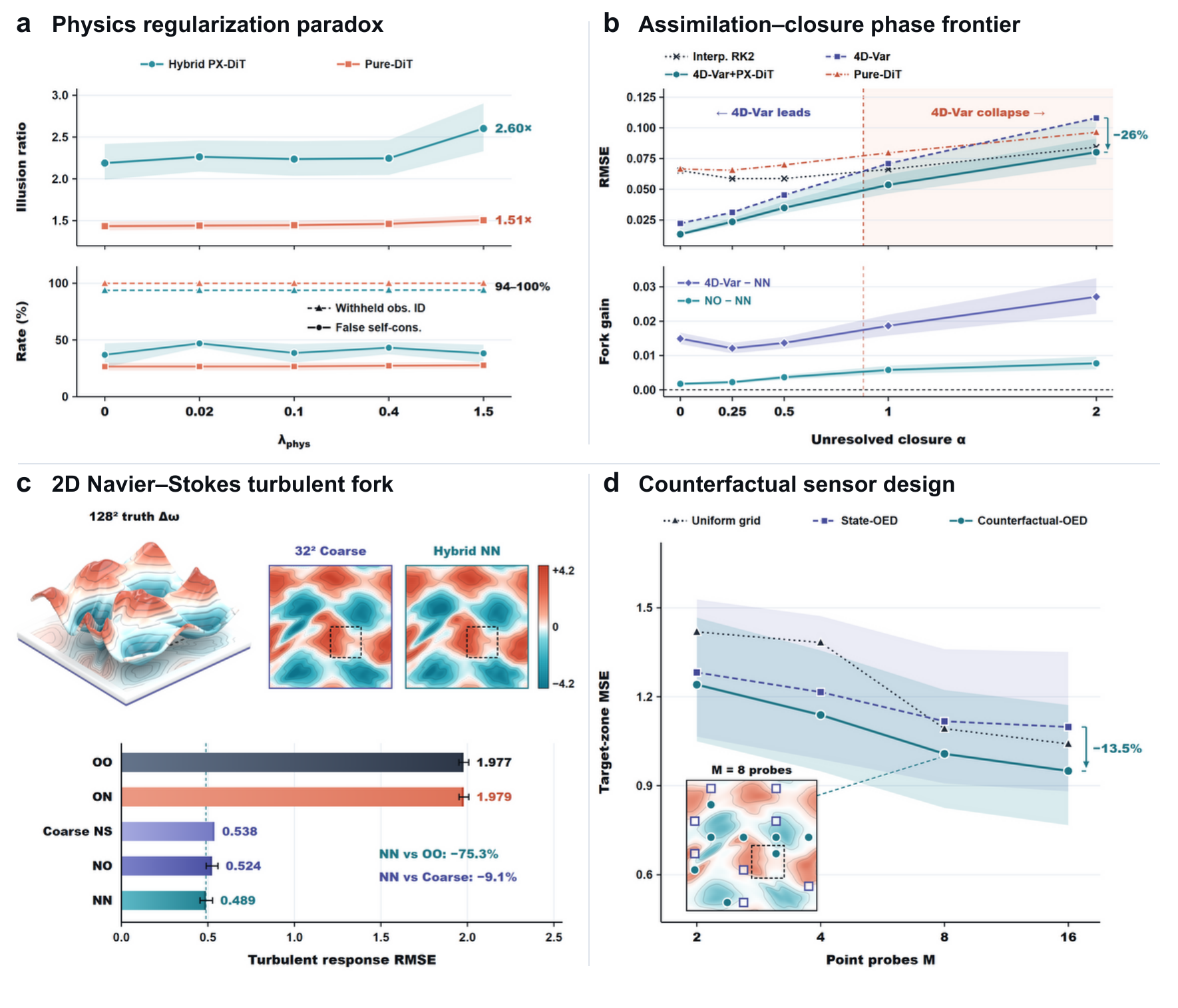}\caption{Frontiers of counterfactual physical AI across regularization, unresolved closure and 2D Navier--Stokes turbulence. a, Physics-residual regularization sweep (\(\lambda_{\mathrm{phys}} \in [0, 1.5]\), five independent seeds \ensuremath{\times} 48 fresh origins \ensuremath{\times} six PDEs): raising \(\lambda_{\mathrm{phys}}\) amplifies the wrong-law illusion ratio (true divided by declared step-1 PDE defect) to 2.60\ensuremath{\times} in hybrid PX-DiT and 1.51\ensuremath{\times} in solver-free Pure-DiT (top), while binary false self-consistency remains 36.9\%--46.9\% and 26.5\%--27.7\% respectively. Withheld future checkerboard sensors break the illusion in 93.8\%--100.0\% of pairs (bottom). b, Assimilation--closure phase frontier across unresolved nonlinear physical closure strength \(\alpha \in [0, 2.0]\) (five seeds \ensuremath{\times} 48 origins): strong-constraint seven-frame 4D-Var beats native interpolation nearly threefold at \(\alpha = 0\) yet collapses above naive interpolation once \(\alpha \ge 1.0\), whereas hybrid 4D-Var + PX-DiT remains lowest error across every regime (top) and its pure counterfactual law-switch gain (NO minus NN) rises monotonically 4.5-fold (bottom). c, 2D incompressible Navier--Stokes turbulent jet-control fork (\(128^2\) RK4 ground truth coarse-grained to a \(32^2\) executable prior, five seeds \ensuremath{\times} 64 flows): three-dimensional relief of the \(128^2\) truth vorticity response \(\Delta\omega\) paired with coarse-solver and hybrid-corrected error maps (top, dashed square marks the downstream control corridor) and five-arm response RMSE bars (bottom), showing coarse NS capturing most of the fork while neural sub-grid closure adds strictly positive pure law-switch gain (+0.0351, \ensuremath{-}9.1\% beyond coarse NS). d, Pre-training nonlinear ensemble Counterfactual-OED in 2D turbulence (64 held-out flows, \(\sigma = 0.08\)): counterfactual-targeted probing outperforms both uniform and state-reconstruction-optimal arrays, cutting target-corridor MSE by 13.5\% versus state-OED at 16 probes (95\% hierarchical CI strictly excludes zero, inset shows 8-probe placement relative to the target corridor, \mbox{\href{PhysCast_Supplement_arXiv.pdf\#NoteS11}{Supplementary Note S11}}).}\label{fig:9}\end{figure}

\needspace{5\baselineskip}
\phantomsection
\subsection*{Observation design and physical projection expand identifiability}
\addcontentsline{toc}{subsection}{Observation design and physical projection expand identifiability}

Up to this point we kept the sensor array fixed. Yet across ocean moorings, wind farms and coastal warning networks, where we place the next instrument often outweighs every architectural tweak. Consider a unit-amplitude sinusoidal tracer of wavenumber eight with unknown sign, watched through full-wavelength block averages. Because every sensor integrates across a complete cycle, two opposite fields return identical zero readings forever, yet spring apart with opposite signs once transport reverses. At lead 2, no deterministic predictor of any capacity can breach the minimax RMSE floor of 1.409. Adding a single noisy probe exposes the geometry immediately (\hyperref[fig:4]{Fig.~4c}). A full-wavelength probe stays blind, and a half-wavelength probe centred on a zero crossing still cancels its positive and negative lobes. Sliding that same half-wavelength probe just a quarter wavelength onto a crest slashes Bayes-optimal response RMSE by 59.3\% (to 0.573) and cuts sign error from 50\% to 5.6\% (\mbox{\href{PhysCast_Supplement_arXiv.pdf\#NoteS1}{Supplementary Note S1}}).

That simple prototype generalizes into an identifiability rule that reframes sparse sensor placement\textsuperscript{\hyperlink{ref:35}{35}} and Bayesian experimental design.\textsuperscript{\hyperlink{ref:36}{36},\hyperlink{ref:37}{37}} Missing parts of the state does not automatically doom a counterfactual forecast. Unobserved modes that cancel identically between the two futures (\(\ker O \cap \ker R\)) are harmless, whereas modes amplified by the intervention (\(\ker O \setminus \ker R\)) set the response ambiguity \(\Delta_{\mathrm{amb}}(y)\) across observationally equivalent states \(\mathcal{E}_\varepsilon(y)\) and enforce an architecture-independent error wall \(\ge \tfrac{1}{2}\Delta_{\mathrm{amb}}(y)\) (\hyperref[sec:methods]{Methods}). Because that wall shifts with the planned law change, sensors positioned to reconstruct today's state are rarely optimal for predicting tomorrow's intervention. Minimizing counterfactual risk \(\mathrm{tr}(R C(O) R^\top)\) aims probes along \(\ker O \setminus \ker R\) rather than spending sensor budget on energetic background eddies that cancel out. Across linear benchmarks, counterfactual-targeted arrays cut response MSE by 57\%--69\% below state-optimal designs (\mbox{\href{PhysCast_Supplement_arXiv.pdf\#NoteS10}{Supplementary Note S10}}). In two-dimensional Navier--Stokes turbulence (\hyperref[fig:9]{Fig.~9d}), state-optimal placement chases energetic vortices outside the control corridor and trails even a uniform grid, whereas ensemble Counterfactual-OED clusters probes over dynamically coupled upstream structures and cuts target-zone MSE by 13.5\% at 16 probes (\mbox{\href{PhysCast_Supplement_arXiv.pdf\#NoteS11}{Supplementary Note S11}}). Even on real 31.1-m Marseille wave-flume records, two response-targeted upstream gauges halve downstream crest error relative to a uniform array (\mbox{\href{PhysCast_Supplement_arXiv.pdf\#NoteS10}{Supplementary Note S10}}). Without changing a single equation or network weight, aiming the instruments at the intervention expands what can be known.

Moving sensors cures geometric blind spots, yet stratified oceans and sheared atmospheres hide a deeper symmetry barrier: blindness to the physical quantity being measured. Picture two equal-thickness fluid layers gliding past each other at opposite velocity offsets \(\pm s\) around a known mean flow, monitored solely by depth-averaged sensors. Swapping the upper and lower layers leaves every depth-mean reading unchanged. Near zero shear, the depth-averaged signal bends only quadratically (\(\cos(k_x s t)\)), opening a flat basin where pre-fork history barely constrains shear magnitude and hides which way the two layers are sliding. Independent confirmation across 191,424 scored trajectories (\hyperref[fig:10]{Fig.~10} and \mbox{\href{PhysCast_Supplement_arXiv.pdf\#NoteS12}{Supplementary Note S12}}) traces this hidden-shear blind spot from diagnosis to cure. Propagating the exact physical trajectory posterior outperforms single-point Gauss--Newton in field accuracy, beats a moment-matched Gaussian sharing the identical mean and variance in probe CRPS and restores near-nominal 90\% coverage (\hyperref[fig:10]{Fig.~10b}, right). Yet a history-only anomaly alarm calibrated to catch out-of-design shear splits cleanly along physical lines (\hyperref[fig:10]{Fig.~10b}, left): it flags all 124 large errors in the high-shear gap, while missing all 36 errors in the near-zero basin because depth-mean history stays quadratically silent near \(s=0\).

Holding the total measurement budget and sensor coordinates strictly fixed while switching solely the final frame from depth-mean to upper-layer concentration (\hyperref[fig:10]{Fig.~10a}) breaks layer-exchange symmetry on the spot. Upper-layer quadrature responds linearly (\(-k_x s t\)) to shear sign, collapsing near-zero upper-layer RMSE 13.9-fold (from 0.321 to 0.023) and depth-mean RMSE 4.1-fold (\mbox{\href{PhysCast_Supplement_arXiv.pdf\#NoteS12}{Supplementary Note S12}}). Once the observable exposes shear direction, combining neural predictors with physical inference obeys a clean engineering recipe (\hyperref[fig:10]{Fig.~10c}). Anchoring PX-DiT to a one-step physical fit and clamping its shift cuts lead-8 upper-layer error by 21.7\% below direct neural regression. Projecting that frozen output just once back onto the measured block averages, via a single exact step of observation-consistent posterior projection,\textsuperscript{\hyperlink{ref:38}{38}} closes the remaining gap altogether, matching three-step physical Gauss--Newton and the exact physical posterior within \(1.6\times 10^{-6}\) (\mbox{\href{PhysCast_Supplement_arXiv.pdf\#NoteS12}{Supplementary Note S12}}).

The same discipline of bounding learned updates by explicit numerical error scales stabilizes multi-step rollouts across the six periodic PDEs without retraining (\hyperref[fig:10]{Fig.~10d}). Reapplying two-frame correction blindly at every step sends PX-DiT drifting to 0.305 RMSE by lead 16 (and drives Graph-U-Net past 1.0). Capping subsequent neural updates with a Richardson step-doubling truncation-error estimate cuts PX-DiT drift 10.9-fold to 0.0280, cleanly beating bare two-frame RK2. Returning finally to hardware records from the Oldenburg wind tunnel confirms that observational alignment bites just as hard in physical experiments: holding the \ensuremath{\pm}30\ensuremath{^\circ} wake forecast fixed, a small apparent increment gain flips sign solely depending on whether cross-scan baseline comparisons use all eight colocated sections or restrict strictly to the seven in-domain sections (\hyperref[fig:10]{Fig.~10d} inset and \mbox{\href{PhysCast_Supplement_arXiv.pdf\#NoteS12}{Supplementary Note S12}}).

\begin{figure}[!htbp]\centering
\renewcommand{\thefigure}{\arabic{figure}}
\setcounter{figure}{9}
\includegraphics[width=\linewidth,height=.72\textheight,keepaspectratio]{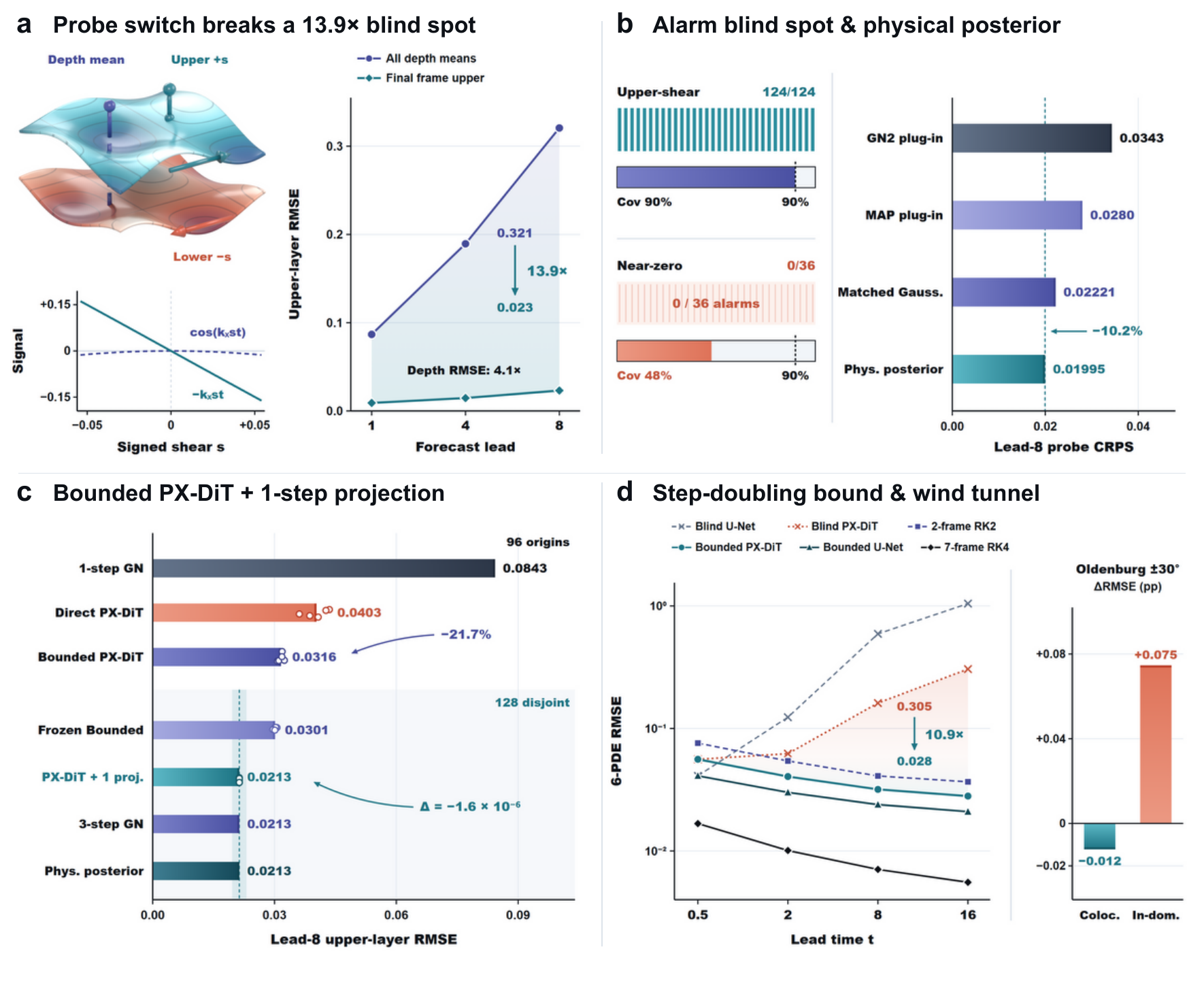}\caption{Changing what the instrument sees, physics-anchored projection and bounded multi-step rollout. a, Two-layer sheared transport with opposite layer offsets \(\pm s\): depth-mean sensing responds only quadratically (\(\cos(k_x s t)\)) and cannot resolve shear sign near zero, whereas switching only the final frame at equal read budget (7 frames \ensuremath{\times} 64 noisy reads) to upper-layer sensing unveils first-order quadrature phase (\(-k_x s t\)), collapsing lead-8 upper-layer RMSE 13.9-fold from 0.32060 to 0.02313 (and depth-mean RMSE 4.1-fold from 0.05583 to 0.01359) across 128 independent near-zero origins. b, History-only prior-switching alarms (384 calibration origins, 128 test origins per gap) catch all 124 large errors in the upper-shear gap yet miss all 36 in the near-zero gap (0\% triggered, left), while on 192 in-design origins the exact physical trajectory posterior beats a moment-matched Gaussian of identical mean and variance in probe CRPS (0.01995 versus 0.02221, right). c, On signed-shear forecasts (five paired seeds, 130,291 parameters per head), bounding learned shifts around a one-step physical fit lowers lead-8 RMSE by 21.7\% versus direct regression (0.03158 versus 0.04034 across 96 origins), and projecting the frozen bounded network once back onto measured block averages across 128 disjoint origins lowers RMSE from 0.03012 to 0.02133, matching three-step physical Gauss--Newton (0.02133) within \(-1.6\times 10^{-6}\) (inside the prespecified \ensuremath{\pm}0.002 equivalence band). d, Independent 32-step free rollout across six periodic PDEs (64 origins \ensuremath{\times} five paired seeds): Richardson step-doubling local-error bounds cut PX-DiT lead-16 error 10.9-fold from blind every-step correction (0.30535 to 0.02804, beating bare two-frame RK2 at 0.03666), with bounded Graph-U-Net reaching 0.02095 and seven-frame modal RK4 0.00555. Inset highlights Oldenburg \ensuremath{\pm}30\ensuremath{^\circ} wind-tunnel cross-scan alignment sensitivity reversing sign from \ensuremath{-}0.012 pp (184 colocated points) to +0.075 pp (161 in-domain points, \mbox{\href{PhysCast_Supplement_arXiv.pdf\#NoteS12}{Supplementary Note S12}}).}\label{fig:10}\end{figure}

\needspace{11\baselineskip}
\phantomsection
\section*{Discussion}
\addcontentsline{toc}{section}{Discussion}
\label{sec:discussion}

PhysCast points to a simple physical principle: counterfactual prediction is governed first by what pre-intervention observations make knowable.\textsuperscript{\hyperlink{ref:1}{1}} An imperfectly reconstructed state can still yield a sharp response whenever its unseen components cancel identically between the old-law and new-law futures. Whenever observationally equivalent states \(\mathcal{E}_\varepsilon(y)\) span a nonzero response ambiguity \(\Delta_{\mathrm{amb}}(y)\), however, any deterministic predictor relying on that record faces a worst-case error of at least \(\tfrac{1}{2}\Delta_{\mathrm{amb}}(y)\) (\mbox{\href{PhysCast_Supplement_arXiv.pdf\#NoteS1}{Supplementary Note S1}}). Response ambiguity therefore separates an observation-limited problem from an algorithmically hard one without referencing any specific model family. Unresolved modes in \(\ker O \setminus \ker R\) also anchor ensemble spread and non-Gaussian posteriors in tangible physics: they trace the fan of admissible futures emerging from indistinguishable present states. That minimax bound applies strictly to deterministic estimators on the stated feasible domain, and the null-space test \(\ker O \subseteq \ker R\) is a finite-dimensional linear noiseless specialization rather than a blanket theorem for arbitrary nonlinear, noisy flows.

Our controlled experiments show why this accounting matters whenever hybrid physics--AI models are benchmarked.\textsuperscript{\hyperlink{ref:2}{2}--\hyperlink{ref:4}{4},\hyperlink{ref:14}{14}} Against measurement-inconsistent block-centre interpolation, frozen PX-DiT sweeps all 576 paired comparisons, whereas against two-frame observation-consistent analysis it wins none. Matched five-seed retraining then removes 89\% of the apparent solver-relative margin, proving that most of the headline gain came from undoing interpolation clipping. Crossing old and new laws independently across the solver and corrector separates equation execution from learned conditioning cleanly, echoing hard-correction ablations in climate emulators\textsuperscript{\hyperlink{ref:39}{39}} while complementing generative branching in PhysDial\textsuperscript{\hyperlink{ref:15}{15}} and laboratory audits in RealPDEBench.\textsuperscript{\hyperlink{ref:16}{16}} Initial reconstructions and sensor operators belong in the main protocol of every scientific machine learning benchmark, not in footnotes. At the same time, our stress tests draw a fair, non-dogmatic map between classical assimilation and learned closure. When the governing equation is exact, classical methods such as 4D-Var, EnKF\textsuperscript{\hyperlink{ref:33}{33}} and physical posteriors routinely match or beat neural correctors. Once unresolved, law-coupled nonlinear physics grows strong enough to break strong-constraint assimilation, pairing an executable solver with learned sub-grid closure\textsuperscript{\hyperlink{ref:5}{5},\hyperlink{ref:6}{6}} slashes response error where neither path succeeds alone. Heavier PDE-residual penalties deepen false self-consistency under misspecified laws (pushing the wrong-law illusion ratio up to 2.60-fold), and strong nominal accuracy certifies neither boundary extrapolation\textsuperscript{\hyperlink{ref:17}{17}} nor active internal graph routing.\textsuperscript{\hyperlink{ref:18}{18}} Radial spectral diagnosis, Richardson step-doubling bounds and one-step observation projection\textsuperscript{\hyperlink{ref:38}{38}} cure PX-DiT's rollout drift and enforce sensor consistency, reminding us that scaling across graph sizes never guarantees stability in time.

Framing identifiability mathematically turns a negative ceiling into a practical rule for designing observing systems. Linking targeted atmospheric observing,\textsuperscript{\hyperlink{ref:40}{40}} PDE Bayesian experimental design\textsuperscript{\hyperlink{ref:35}{35}--\hyperlink{ref:37}{37}} and held-out instrument audits,\textsuperscript{\hyperlink{ref:41}{41},\hyperlink{ref:42}{42}} our results argue that sensors should be placed where the planned intervention amplifies unseen modes. Across our analytic probe bound, linear benchmarks, two-dimensional turbulence and Marseille wave-flume records, counterfactual-targeted arrays consistently outperform state-reconstruction arrays. Where moving a sensor hits a symmetry wall, changing the measured physical quantity breaks layer-exchange symmetry near zero shear, and a single physical projection locks predictions back onto recorded block averages. Across the systems studied here, redesigning what is measured often buys far more accuracy than scaling up the neural network.

Scope and empirical boundaries must stay just as explicit. Compositional generative architectures highlight the promise of recombining physical modules,\textsuperscript{\hyperlink{ref:11}{11},\hyperlink{ref:12}{12}} while PhysCast pairs that modularity with verification discipline: keep known laws executable on the numerical path, confine learned closures to bounded residuals, and distinguish constitutive-law interventions from observation-operator shifts. Neither zero-mean output centring nor field-permutation equivariance enforces local conservation laws on its own. Likewise, the lossless mechanical-port balance (\(P_A + P_B = 0\))\textsuperscript{\hyperlink{ref:43}{43}} in \mbox{\href{PhysCast_Supplement_arXiv.pdf\#NoteS7}{Supplementary Note S7}} defines an interface specification rather than validating arbitrary mechanical assemblies, and the relativistic tidal clock analysis in \mbox{\href{PhysCast_Supplement_arXiv.pdf\#NoteS8}{Supplementary Note S8}} stands as an independent inverse-problem audit. Controlled numerical forks deliver exact paired counterfactual references because both branches depart from one resolved state. By contrast, the audited wave-flume, wind-farm and wind-tunnel records serve as independent prediction and alignment audits rather than randomized physical interventions sharing identical pre-fork histories (Supplementary Notes \mbox{\href{PhysCast_Supplement_arXiv.pdf\#NoteS10}{S10}} and \mbox{\href{PhysCast_Supplement_arXiv.pdf\#NoteS12}{S12}}). This work therefore supplies a mathematical identifiability framework, controlled numerical counterfactuals and independent engineering audits. Certifying counterfactual physical AI on operating infrastructure will require dedicated physical experiments that prepare matched pre-intervention states and deliberately branch the governing condition.

\needspace{11\baselineskip}

\phantomsection
\section*{Methods}
\addcontentsline{toc}{section}{Methods}
\label{sec:methods}

\phantomsection
\subsection*{Defining a physical problem and replacing its law}
\addcontentsline{toc}{subsection}{Defining a physical problem and replacing its law}

A problem specification fixes the ordered state fields, the differential operators acting on each field, the admissible directed exchanges, the spatial domain and boundary conditions, the observation map and the output units. Throughout, we keep three time coordinates strictly separate: observation times determine which readings enter the forecast origin, physical lead specifies the future state or measurement being scored, and the generative sampling coordinate indexes denoising steps of a single forecast member. Keeping these three axes distinct ensures that changing the sampling schedule can never masquerade as altering physical propagation speed. The elementary equations share a nondimensional square domain and scalar state fields. The eight columns of the local coefficient array multiply, in order, the two second derivatives, the negative first derivatives along both axes, a linear term, negative cubic reaction, nonlinear transport along the first axis and the negative biharmonic operator, with signed coefficients permitting propagation reversal. Each row of the exchange matrix specifies which neighbouring fields drive that state, so severing field 2's influence on field 1 simply zeros row 1, column 2 and re-evaluates both the updated tendency and its numerical prior. Boundary conditions enter directly through the finite-difference stencil, using periodic wrapping in the six-law atlas and reflected ghost cells (with signs chosen for zero normal derivative or zero boundary value) in the broader transfer suite. Boundary behaviour thus reaches the state-wise transformer through computed fields and rates, whereas the separate joint two-field model also conditions explicitly on a boundary label.

This interface gives law replacement an exact operational meaning. Any coefficient, directed edge or implemented stencil can be swapped at inference while keeping the state-wise weights fixed, whereas adding a genuinely new operator requires a numerical discretization, compatible units, observable verification targets and renewed testing of whether learned corrections still help. Every feature slot must preserve the physical meaning used during training. For a mechanical module in generalized coordinates \(q\), a point force \(F\) acting at velocity \(J\dot q\) contributes generalized force \(J^\top F\), preserving equality between point power and generalized power. With outward powers defined consistently, an ideal lossless interface satisfies \(P_A+P_B=0\), while explicit energy storage or dissipation enters the balance at its own rate. Drawing a directed edge inside the field transformer imposes none of these mechanical invariants on its own. They belong to the physical module and provide independent audits of any learned closure.

\needspace{5\baselineskip}

\phantomsection
\subsection*{Reconstructing the origin from measurements}
\addcontentsline{toc}{subsection}{Reconstructing the origin from measurements}

The reference field lives on \(32\times32\) cell centres over \([0,2\pi)^2\), initialized from 14 Fourier modes and sampled across seven frames spaced by 0.1 time units. Each instrument reading averages a disjoint \(4\times4\) block and adds independent Gaussian noise of standard deviation 0.01, and the state-wise forecast reads the second and seventh frames, separated by one physical forecast step. Native interpolation applies periodic linear interpolation from block centres along each axis. To satisfy the sensor operator exactly, let \(I\) denote the one-dimensional interpolation matrix, \(H_1\) the block-averaging operator and \(L=I(H_1 I)^{-1}\). Because \(H_1L\) equals the identity on the coarse grid, the two-dimensional lift \(\mathcal L(y)=LyL^\top\) satisfies \(H\mathcal L(y)=y\). Given readings \(y_2, y_7\) and numerical propagator \(P\), the observation-consistent analysis is

\begin{equation}\label{eq:2}
b=P(\mathcal L(y_2)),\qquad x_{\rm a}=b+\mathcal L(y_7-Hb).
\end{equation}

Here the innovation modifies the background solely through the specified lift, leaving the orthogonal component of \(b\) to carry dynamical information forward from the earlier frame while recovering the final reading (noise included) exactly. A noise-aware filter with known error covariances could damp that innovation further, whereas choosing the exact right inverse keeps the baseline transparent, deterministic and directly comparable when isolating initialization sensitivity.

For general evolution within a physically feasible state domain \(\mathcal{F}\) (bounded by energy, amplitude or constitutive limits so ambiguity remains well-posed), let \(O\) map an initial state \(u\in\mathcal{F}\) to its allowed observation history and let \(R(u)=\Phi_N(u)-\Phi_O(u)\) map that state to the target response under a governing-law change from O to N. Given noisy readings \(y\) with tolerance \(\varepsilon\ge 0\), define the observationally equivalent state set \(\mathcal{E}_\varepsilon(y)=\{u\in\mathcal{F}:\|O(u)-y\|\le\varepsilon\}\) and its response ambiguity \(\Delta_{\mathrm{amb}}(y)=\sup_{u_1,u_2\in\mathcal{E}_\varepsilon(y)}\|R(u_1)-R(u_2)\|\). Any deterministic predictor depending solely on \(y\) incurs worst-case error at least \(\tfrac{1}{2}\Delta_{\mathrm{amb}}(y)\), whereas an exact probabilistic posterior over \(\mathcal{E}_\varepsilon(y)\) reflects the irreducible fan of physically admissible responses. In the linear noiseless limit (\(\varepsilon=0\)), \(R\) is uniquely identifiable from \(O\) if and only if \(\ker O\subseteq\ker R\):\textsuperscript{\hyperlink{ref:44}{44}} unobservable modes inside \(\ker O\cap\ker R\) cancel out between branches without harming response accuracy, whereas modes in \(\ker O\setminus\ker R\) are amplified by the law change. Adding a sensor while retaining existing measurements, or augmenting the observation with an additional quantity, contracts \(\mathcal{E}_\varepsilon(y)\) monotonically, shrinking \(\Delta_{\mathrm{amb}}(y)\) and, under a fixed-prior linear-Gaussian model, posterior covariance risk \(\mathrm{tr}(R C(O) R^\top)\) before any neural weight is trained. These statements distinguish irreducible observation-limited ambiguity from numerical discretization error and from error introduced by learning.

\needspace{5\baselineskip}

\phantomsection
\subsection*{Identifiability statements and their scope}
\addcontentsline{toc}{subsection}{Identifiability statements and their scope}

\textbf{Definition 1 (observational equivalence).} For a feasible state set \(\mathcal{F}\), observation map \(O\) and tolerance \(\varepsilon\ge 0\), two states are observationally equivalent at record \(y\) when both belong to \(\mathcal{E}_\varepsilon(y)=\{u\in\mathcal{F}:\|O(u)-y\|\le\varepsilon\}\). \textbf{Definition 2 (counterfactual response).} For the original and intervened evolution maps \(\Phi_O\) and \(\Phi_N\) at the specified forecast lead, the response is \(R(u)=\Phi_N(u)-\Phi_O(u)\). The target may be the full state or a stated linear measurement of that state, while the observation map and response target must be kept distinct. \textbf{Definition 3 (response ambiguity).} The diameter \(\Delta_{\mathrm{amb}}(y)=\sup\{\|R(u_1)-R(u_2)\|:u_1,u_2\in\mathcal{E}_\varepsilon(y)\}\) measures the largest separation between responses compatible with the same observation record and feasible-state constraints.

\textbf{Proposition 1 (deterministic minimax lower bound).} For any deterministic estimate \(\hat r(y)\) based only on \(y\), \(\sup_{u\in\mathcal{E}_\varepsilon(y)}\|\hat r(y)-R(u)\|\ge\tfrac{1}{2}\Delta_{\mathrm{amb}}(y)\). To see this, choose any admissible pair \(u_1,u_2\in\mathcal{E}_\varepsilon(y)\). By the triangle inequality, \(\|R(u_1)-R(u_2)\|\le\|R(u_1)-\hat r(y)\|+\|\hat r(y)-R(u_2)\|\), so at least one of the two errors is no smaller than half the pairwise response separation. Taking the supremum over admissible pairs gives the stated bound. This is a worst-case statement for deterministic prediction, not a lower bound on every average-case or Bayesian risk.

\textbf{Proposition 2 (linear noiseless criterion).} If \(O\) and \(R\) are linear on the admissible state-difference space, the response is uniquely determined by noiseless observations if and only if \(\ker O\subseteq\ker R\). If the inclusion holds, states with the same observation differ only by directions that leave the response unchanged, so \(R\) factors through \(O\) on the observable range. If it fails, an admissible null direction of \(O\) changes \(R\) and produces indistinguishable observations with different counterfactual responses. This criterion is the finite-dimensional linear specialization used in \mbox{\href{PhysCast_Supplement_arXiv.pdf\#NoteS1}{Supplementary Note S1}}. It is not asserted as a complete characterization for arbitrary nonlinear, noisy systems. \textbf{Corollary (nested observations).} If an added sensor or an augmented observable supplies additional information without removing the original measurements, the new feasible set is a subset of the old one for a data record consistent with both. Its response diameter therefore cannot increase. A corresponding monotonic reduction in posterior covariance risk additionally requires the stated linear-Gaussian, fixed-prior assumptions and is not claimed for arbitrary nonlinear posterior models.

\needspace{5\baselineskip}

\phantomsection
\subsection*{PX-DiT architecture for a variable number of coupled fields}
\addcontentsline{toc}{subsection}{PX-DiT architecture for a variable number of coupled fields}

Throughout this study, PX-DiT denotes PhysCast's Physical-Exchange Diffusion Transformer, a permutation-equivariant, graph-coupled clean-output diffusion transformer. The numerical prior integrates each 0.5-unit physical step with the explicit midpoint method (RK2) at substeps of 0.125, evaluating linear operators with centred finite differences and nonlinear transport with a skew-symmetric stencil. For each state, the network ingests nine fine-grid channels: the current and earlier analyses, the upcoming midpoint prior, local and exchange rates scaled by the 0.5-unit physical step, the current residual iterate, two spatial coordinates and a binary marker locating nominal block centres (while the block-averaging operator itself is tracked separately). In the deterministic mean branch, both the residual sample and sampling coordinate are fixed to zero. A stride-4, kernel-4 convolution embeds each \(4\times4\) patch into 48 features (64 spatial tokens per state) augmented with fixed sine--cosine positional encodings, while a two-layer SiLU multilayer perceptron maps 11 per-state conditioning scalars to width 48 to modulate every patch of that field. Eight PDE coefficients are normalized by fixed scales (0.05, 0.05, 0.35, 0.35, 0.25, 0.4, 0.55 and 0.00006), alongside incoming and outgoing exchange-weight sums and the sampling coordinate. Fixing these scales up front accommodates the wide magnitude gap between biharmonic and transport coefficients without peeking at query statistics.

Each of three transformer blocks exchanges local imbalances across connected fields before mixing patches spatially: for patch feature \(v_{i,p}\), the incoming message applies a learned linear projection and scalar gate to \(\sum_j A_{ij}(v_{j,p}-v_{i,p})\). Four attention heads then mix the 64 tokens within each field, followed by a GELU feed-forward block expanding width 48 to 144 and back, with shifts, scales and residual gates supplied by the context vector through adaptive layer normalization.\textsuperscript{\hyperlink{ref:45}{45},\hyperlink{ref:46}{46}} Because identical weights act on every state, jointly relabelling states, coefficients and both graph indices permutes the output equivariantly, though because the exchanged channels are learned features this symmetry does not by itself enforce physical conservation. A final layer normalization and linear projection decode each 48-dimensional token back into 16 grid cells. The mean and residual branches carry independent weights of 130,291 parameters each, and a source-only refit on 288 trajectories updated only their two output projections (1,568 parameters total). Three frozen checkpoint pairs were evaluated on the fresh six-equation cohort, while target support trajectories in the adaptation experiments remained strictly disjoint from queries. \mbox{\href{PhysCast_Supplement_arXiv.pdf\#NoteS9}{Supplementary Note S9}} documents the separate two-field direct-lead model alongside full dataset, seed and compute records.

Tracing a single 16-cell patch shows how a law swap propagates through the corrector. Flipping the transport coefficient alters the finite-difference rate across those 16 cells, updates their midpoint prior and shifts the scalar context broadcast to every patch of that field, while pre-fork observation channels (and, in the residual branch, initial Gaussian noise) stay strictly identical. Self-attention spreads the change across distant patches and graph edges relay it to coupled fields, yet once the network runs on step 1 only the numerical solver carries subsequent steps forward. For that reason, the crossed assignments in \hyperref[fig:5]{Fig.~5} switch the entire corrector pathway at once, separating solver propagation from full corrector conditioning while the internal edge perturbation below isolates inter-field message flow inside the frozen weights.

\needspace{5\baselineskip}

\phantomsection
\subsection*{The object generated by PX-DiT}
\addcontentsline{toc}{subsection}{The object generated by PX-DiT}

Let \(p\) be the numerical prior at the next physical step, \(m\) its learned mean correction and \(x^\star\) the resolved training target. After scaling the clean residual \(x^\star-p-m\) by its source training scale, denote it by \(r\). An independent standard Gaussian field \(\epsilon\) supplies the starting point. The training input at a uniformly sampled coordinate \(s\) and the corresponding velocity used at inference are

\begin{equation}\label{eq:3}
z_s=(1-s)\epsilon+s r,\qquad v_\theta(z_s,s,c)=\frac{d_\theta(z_s,s,c)-z_s}{1-s}.
\end{equation}

Here \(c\) includes the reconstructed history, numerical prior, rates and coefficient and graph inputs. The network regresses the clean target with squared error, connecting the transformer to clean-output denoising and straight-path flow matching.\textsuperscript{\hyperlink{ref:45}{45},\hyperlink{ref:47}{47},\hyperlink{ref:48}{48}} Starting at \(s=0\), four Euler updates at \(s=\frac{j}{4}\) take \(z\) to \(z+\frac{d_\theta-z}{4-j}\) for \(j=0,1,2,3\). The final update returns the last clean estimate without any singular evaluation at \(s=1\), and all four updates concern the next half-unit physical step. For ensemble member \(k\), the two network outputs meet the numerical solution only when the next field is assembled. Write \(C(v)=v-\langle v\rangle_{xy}\) for subtraction of the per-state spatial mean, \(m_\phi(c)\) for the raw mean output and \(z^{(k)}_1\) for the final sampled residual. The source training scales \(\sigma_m\) and \(\sigma_r\) convert each output back to field units, yielding

\begin{equation}\label{eq:4}
u^{(k)}_{n+1}=p_{n+1}+\sigma_m C\!\left(m_\phi(c)\right)+\sigma_r C\!\left(z^{(k)}_1\right).
\end{equation}

Both learned corrections integrate to zero over each field, leaving the spatial mean strictly to the physical step (including mean shifts driven by reaction or directed exchange), while local fluxes can still differ from the reference. Physics thus enters at three explicit points: the discretized equation advances the prior, live local and exchange rates feed the network, and zero-mean centring constrains the output without imposing auxiliary PDE-residual training penalties.\textsuperscript{\hyperlink{ref:49}{49},\hyperlink{ref:50}{50}}

\needspace{5\baselineskip}

\phantomsection
\subsection*{Testing the directed exchange in frozen PX-DiT weights}
\addcontentsline{toc}{subsection}{Testing the directed exchange in frozen PX-DiT weights}

We distinguished a physical-field perturbation from one injected directly inside the network. In the two-state system, we first perturbed the sending field and recomputed all physical inputs. In the internal test, we held every physical input fixed and added a 48-component vector, evenly spaced from \(-1\) to \(1\), at sender patch 27 (zero-based) immediately before the first exchange. Recording the largest absolute shift in both the first received message and the raw final readout on the receiving field, we ran each pair with the directed edge intact and then severed, holding the mean branch at sampling coordinate zero and the residual branch on the same Gaussian latent at coordinate 0.5. Because the internal perturbation never enters the numerical solver, this contrast isolates feature transmission across the graph itself. In a three-state system, we simultaneously permuted the current and previous analyses, coefficients, both graph indices and the matched Gaussian noise, then compared the permuted prior, mean, residual and final draw against the relabelled originals to verify invariance to arbitrary channel numbering. We also checked the instrumented single-step forecast against the standard sampler. Across four analytic input seeds and three frozen checkpoint pairs (12 combinations, 21 readouts each), Source Data archive all 252 values together with code hashes and replay scripts. Whereas this test audits internal information routing at fixed weights, the forecast experiments below score that same network against independent physical truth.

\needspace{5\baselineskip}

\phantomsection
\subsection*{Paired forecasts, reference and scoring}
\addcontentsline{toc}{subsection}{Paired forecasts, reference and scoring}

Before running predictions in the fresh evaluation, we prespecified 24 origins, two analyses, four leads and a primary comparison at lead 2, pairing origin indices and observation noise across all methods and all six equations. From each analysis, an uncorrected RK2 arm runs alongside a learned arm that applies PX-DiT on the first physical step before rolling each member forward independently with RK2. Three frozen network pairs each draw eight members, and at every origin we take the ensemble-mean field within each checkpoint, compute RMSE against the reference across states and cells, and average across checkpoints. Because cells, ensemble members and reused seeds across equations are not independent realizations, the origin serves as the sole resampling unit, with pointwise 95\% percentile intervals formed from 10,000 paired origin resamples characterizing sampling variability under the specified generator at that equation and lead. An independent reference solver implements the identical spatial discretization in double precision using fourth-order Runge--Kutta (RK4) steps of 0.025. Halving this step on the first two origins per setting yielded a maximum field RMSE of \(4.05\times10^{-9}\) across the checked leads, tightly bounding temporal integration error on this mesh. In \hyperref[fig:4]{Fig.~4}, subtracting each block's mean error and expanding the square splits total mean squared error identically into mean squared block bias and within-block mean squared deviation. Complete equation specifications, paired initializations and the earlier independent reconstruction study are documented in the Supplementary Information.

For each law switch, we scored the forecast response between divergent futures against the reference difference from the same resolved origin. Both analyses in the joint experiment ingested readings 2 and 7, with the consistent analysis propagating reading 2 forward under the historical law up to the fork. Across the four assignments OO, ON, NO and NN, the first letter designates the propagator and the second designates the complete first-step corrector (candidate prior, evaluated rates and conditioning), with O retaining the historical law and N applying the intervention. Subtracting the matching all-old forecast at every origin, while sharing history and random draws across branches and analyses, isolates the forecast response, and uncorrected RK2 uses the identical analysis. At lead 2 we scored each checkpoint's eight-member ensemble-mean response against the independent RK4 difference by field RMSE and averaged the three checkpoint scores per origin prior to inference. Both switches and analyses reused all 32 origins, producing 1,664 repeated-measurement rows, so we resampled whole origins 10,000 times to form pointwise percentile intervals for every prespecified paired contrast and for its shift across reconstructions. In a companion distribution experiment at lead 0.5, we kept both the mean corrector and propagator on the changed law, swapped only the residual condition, and recentered both ensembles cell by cell onto the same deterministic mean. Using two independent noise batches yields an unbiased estimate of the squared conditional variance difference without finite-sample squaring bias. Marginal CRPS, the multivariate energy score, coverage, interval width and realized decision loss probe distinct distributional properties.\textsuperscript{\hyperlink{ref:51}{51}--\hyperlink{ref:53}{53}} Full protocols and sampling units appear in \mbox{\href{PhysCast_Supplement_arXiv.pdf\#NoteS2}{Supplementary Note S2}} and \mbox{\href{PhysCast_Supplement_arXiv.pdf\#NoteS9}{Supplementary Note S9}}.

\needspace{5\baselineskip}

\phantomsection
\subsection*{Crossed retraining and independent fork tests}
\addcontentsline{toc}{subsection}{Crossed retraining and independent fork tests}

All four retraining policies shared identical source fields, trajectories and targets drawn from 96 source origins, each supplying three causal seven-frame windows. The policies differed solely in initial analysis: interpolation, two-frame block-consistent reconstruction, a mixed batch (four interpolations, two one-frame lifts and two consistent reconstructions), or a seven-frame variational analysis linking seven readings across six differentiable RK2 advances via 16 Adam updates that penalize observation mismatch alongside initial-increment magnitude and roughness. Across five seeds per policy, both PX-DiT heads were trained from scratch for 120 AdamW updates (batch size 8, learning rate 0.0003, weight decay 0.0001), with eight generated members sharing the first-step correction schedule. Core large-scale multi-equation, transfer and engineering-domain suites ran on a 4\ensuremath{\times} NVIDIA H100 GPU server, whereas these fixed-budget retraining contrasts ran on a local NVIDIA RTX 5060 Laptop GPU and the standalone fine-to-coarse Burgers closure calculation ran on CPU.

Training origins, the 64 field-test origins and the 64 fork-test origins were strictly disjoint, with equations and leads reusing origins within each split. Within every origin and training seed, the six-equation mean weights equations equally, and we then resampled origins and training seeds independently with replacement 10,000 times while preserving their crossing and method, law and analysis pairings (deterministic contrasts resample origins only). All reported bands are pointwise percentile intervals. The lead-2 locked-mean distribution contrast uses the same fork origins with explicitly coupled noise, and we report field-error reduction relative to RK2 separately from the response-error difference between NO and NN. Seven-frame ensemble Kalman filtering used 32 members, a background spectrum estimated from source training fields, and localization and inflation tuned on 16 held-out development origins, forecasting on the identical grid, output horizon and reference as the learned correctors. Comparing two-frame and seven-frame analyses simultaneously varies both algorithm and historical window length. Neural baselines, component ablations, compute records, spatial refinement and three-seed cross-architecture wrong-law audits appear in \mbox{\href{PhysCast_Supplement_arXiv.pdf\#NoteS10}{Supplementary Note S10}}, where withheld future measurements are released exclusively for retrospective law discrimination.

\needspace{5\baselineskip}

\phantomsection
\subsection*{Physical observation records}
\addcontentsline{toc}{subsection}{Physical observation records}

In the laboratory wave experiment, time is aligned to the archived packet coordinate, envelopes are restored to millimetres using case-specific scales, and the last-gauge trace was verified directly against the held packet in the original wave-flume archive. The Hill of Towie benchmark uses active power, wind speed, rotor speed and blade pitch sampled every 10 s over the 60 s preceding each origin: four January dates trained the site model, 24 January guided model selection, 27 January handled calibration, and held-out origins spaced every 120 s on 30 January and 2 February 2026 provided evaluation. Each stochastic arm drew 64 members across three sampling seeds, averaging marginal power scores equally across both turbines and both dates at each lead. Individual turbine scores, point forecasts, packet comparisons and storm results are itemized in \mbox{\href{PhysCast_Supplement_arXiv.pdf\#NoteS6}{Supplementary Note S6}}. In the computational wave tank, paired old and new frequency programs shared identical pre-fork forcing and phase, scored across 51 downstream elevations per origin with readout-gain uncertainty quantified across five ridge fits and 64 origins. In FAST.Farm, six initial yaw contrasts already diverged at the last pre-intervention sample and were excluded. Shifting the yaw command from 160.0 to 160.5 s produced six admissible contrasts across two farm layouts, each matching all 21,996 channel-time entries through 160.0 s. Native generator power was averaged across the 80 half-second samples in (280, 320] s against a shared baseline within each layout, while the physical gauge-placement study used separate wave packets for sensor selection and spatial reconstruction testing.

In the independent confirmation bundle (\mbox{\href{PhysCast_Supplement_arXiv.pdf\#NoteS12}{Supplementary Note S12}}), 191,424 row-level scores across seven tables were audited with paired origin-level resampling and multiplicity-adjusted 95\% confidence intervals. The 32-step free-rollout comparison across six periodic PDEs (64 confirmation origins, five paired seeds) bounded subsequent corrections by the Richardson step-doubling local error estimate (one full RK2 step minus two half steps). In the two-layer sheared transport system (equal-thickness layers translating at \(\pm s\) around a known mean velocity), non-Gaussian trajectory posteriors were integrated over observation likelihoods (192 in-design and 64 prior-gap origins), history-only log-Bayes-factor alarms were calibrated on 384 origins and tested on 320 origins, and the equal-budget instrument switch (128 near-zero origins, seven frames of 64 noisy reads) replaced only the final frame's depth-mean reading with an upper-layer reading. Signed-shear PX-DiT heads (130,291 parameters each, five paired seeds, 768 train / 64 dev / 96 confirm origins) were reproduced byte-identically from random initialization on an RTX 5060 GPU (95.4 s) and evaluated on 128 disjoint origins before and after one Gauss--Newton observation projection against a prespecified \ensuremath{\pm}0.002 equivalence band. Oldenburg wind-tunnel \(\pm 30^\circ\) transverse profiles were normalized by reference inflow speed \(U_{\mathrm{ref}}\), averaged equally across stations within each angle and then across angles under both colocated (8 sections, 184 points) and strictly in-domain interpolation support (7 sections, 161 points) criteria.

\needspace{11\baselineskip}

\phantomsection
\section*{Data availability}
\addcontentsline{toc}{section}{Data availability}

All Source Data underlying main-text Figs. 1--10 and Supplementary Figs. S1--S11, including governing-equation protocols, frozen checkpoint weights, random seeds, per-origin forecast and intervention scores, paired bootstrap contrasts, and figure plotting tables, accompany this manuscript for peer review and will be deposited in a permanent public archive (Zenodo) with a citable DOI upon publication. Public engineering and geophysical benchmarks audited here derive from the Marseille laboratory wave-flume dataset,\textsuperscript{\hyperlink{ref:21}{21},\hyperlink{ref:22}{22}} the Hill of Towie wind-farm SCADA archive,\textsuperscript{\hyperlink{ref:24}{24}} the Oldenburg wind-tunnel wake campaign, and the IBTrACS Western Pacific tropical-cyclone archive.\textsuperscript{\hyperlink{ref:26}{26}} Exact case indices, gauge locations, physical unit scales, and file provenance are itemized in \mbox{\href{PhysCast_Supplement_arXiv.pdf\#NoteS9}{Supplementary Note S9}}.

\needspace{11\baselineskip}

\phantomsection
\section*{Code availability}
\addcontentsline{toc}{section}{Code availability}

The PhysCast dual-path solver, PX-DiT training and inference code, replay verification scripts (\texttt{verify.\allowbreak{}py}), and figure-generation scripts are provided with the submission for editorial and peer-review evaluation and will be archived in a permanent, DOI-minting public repository upon publication to ensure full computational reproducibility in accordance with Nature Computational Science standards.

\needspace{11\baselineskip}

\phantomsection
\section*{Acknowledgements}
\addcontentsline{toc}{section}{Acknowledgements}

We acknowledge computational support from the State Key Laboratory of Ocean Sensing, Ocean College, and the Institute of Fundamental and Transdisciplinary Research at Zhejiang University. AI-assisted tools were used solely to assist with language polishing, plotting-code refactoring, and typesetting. All numerical experiments, verification scripts, and scientific claims were authored, executed, and audited by the authors.

\needspace{11\baselineskip}

\phantomsection
\section*{Author contributions}
\addcontentsline{toc}{section}{Author contributions}

T.Y. conceived the study, formulated the theoretical identifiability framework and PX-DiT architecture, implemented the numerical solvers and experiments, analysed the data, generated the figures, and wrote the original manuscript. L.W. supervised the project, guided the physical formulation and engineering-domain interpretation, acquired resources, and critically revised the manuscript. Both authors reviewed and approved the final manuscript.

\needspace{11\baselineskip}

\phantomsection
\section*{Competing interests}
\addcontentsline{toc}{section}{Competing interests}

The authors declare no competing interests.

\needspace{11\baselineskip}

\FloatBarrier\section*{References}

{\fontsize{9}{10.7}\selectfont\raggedright\setlength{\parindent}{0pt}\setlength{\parskip}{1pt}

\begin{samepage}[1]\hypertarget{ref:1}{} Judea Pearl. Causality: Models, Reasoning, and Inference. Cambridge University Press, 2nd edn (2009). \url{https://doi.org/10.1017/CBO9780511803161}\par\end{samepage}

\begin{samepage}[2]\hypertarget{ref:2}{} Remi Lam, Alvaro Sanchez-Gonzalez, Matthew Willson, Peter Wirnsberger, Meire Fortunato, Ferran Alet et al. Learning skillful medium-range global weather forecasting. Science 382(6677), 1416--1421 (2023). \url{https://doi.org/10.1126/science.adi2336}\par\end{samepage}

\begin{samepage}[3]\hypertarget{ref:3}{} Ilan Price, Alvaro Sanchez-Gonzalez, Ferran Alet, Tom R. Andersson, Andrew El-Kadi, Dominic Masters et al. Probabilistic weather forecasting with machine learning. Nature 637, 84--90 (2025). \url{https://doi.org/10.1038/s41586-024-08252-9}\par\end{samepage}

\begin{samepage}[4]\hypertarget{ref:4}{} Cristian Bodnar, Wessel P. Bruinsma, Ana Lucic, Megan Stanley, Anna Allen, Johannes Brandstetter et al. A foundation model for the Earth system. Nature 641, 1180--1187 (2025). \url{https://doi.org/10.1038/s41586-025-09005-y}\par\end{samepage}

\begin{samepage}[5]\hypertarget{ref:5}{} Dmitrii Kochkov, Janni Yuval, Ian Langmore, Peter Norgaard, Jamie Smith, Griffin Mooers et al. Neural general circulation models for weather and climate. Nature 632, 1060--1066 (2024). \url{https://doi.org/10.1038/s41586-024-07744-y}\par\end{samepage}

\begin{samepage}[6]\hypertarget{ref:6}{} Enrui Zhang, Adar Kahana, Alena Kopani\v{c}\'akov\'a, Eli Turkel, Rishikesh Ranade, Jay Pathak et al. Blending neural operators and relaxation methods in PDE numerical solvers. Nature Machine Intelligence (2024). \url{https://www.nature.com/articles/s42256-024-00910-x}\par\end{samepage}

\begin{samepage}[7]\hypertarget{ref:7}{} Lu Lu, Pengzhan Jin, Guofei Pang, Zhongqiang Zhang, George Em Karniadakis. Learning nonlinear operators via DeepONet based on the universal approximation theorem of operators. Nature Machine Intelligence 3, 218--229 (2021). \url{https://doi.org/10.1038/s42256-021-00302-5}\par\end{samepage}

\begin{samepage}[8]\hypertarget{ref:8}{} Zongyi Li, Nikola Kovachki, Kamyar Azizzadenesheli, Burigede Liu, Kaushik Bhattacharya, Andrew Stuart et al. Fourier Neural Operator for Parametric Partial Differential Equations. International Conference on Learning Representations (2021). \url{https://arxiv.org/abs/2010.08895}\par\end{samepage}

\begin{samepage}[9]\hypertarget{ref:9}{} Maximilian Herde, Bogdan Raoni\'c, Tobias Rohner, Roger K\"appeli, Roberto Molinaro, Emmanuel de B\'ezenac et al. Poseidon: Efficient Foundation Models for PDEs. Advances in Neural Information Processing Systems 37, 72525--72624 (2024). \url{https://proceedings.neurips.cc/paper_files/paper/2024/hash/84e1b1ec17bb11c57234e96433022a9a-Abstract-Conference.html}\par\end{samepage}

\begin{samepage}[10]\hypertarget{ref:10}{} Zhanhong Ye, Xiang Huang, Leheng Chen, Zining Liu, Bingyang Wu, Hongsheng Liu et al. PDEformer-1: A Foundation Model for One-Dimensional Partial Differential Equations. Preprint at arXiv:2407.06664 (2024). \url{https://arxiv.org/abs/2407.06664}\par\end{samepage}

\begin{samepage}[11]\hypertarget{ref:11}{} Tailin Wu, Takashi Maruyama, Long Wei, Tao Zhang, Yilun Du, Gianluca Iaccarino et al. Compositional Generative Inverse Design. International Conference on Learning Representations (2024). \url{https://arxiv.org/abs/2401.13171}\par\end{samepage}

\begin{samepage}[12]\hypertarget{ref:12}{} Tao Zhang, Zhenhai Liu, Feipeng Qi, Yongjun Jiao, Tailin Wu. M2PDE: Compositional Generative Multiphysics and Multi-component PDE Simulation. Proceedings of Machine Learning Research 267, 75638--75666 (2025). \url{https://proceedings.mlr.press/v267/zhang25bb.html}\par\end{samepage}

\begin{samepage}[13]\hypertarget{ref:13}{} Tianrun Gao, Haoren Zheng, Wenhao Deng, Haodong Feng, Tao Zhang, Ruiqi Feng et al. GenCP: Towards Generative Modeling Paradigm of Coupled Physics. International Conference on Learning Representations (2026). \url{https://arxiv.org/abs/2601.19541}\par\end{samepage}

\begin{samepage}[14]\hypertarget{ref:14}{} Nick McGreivy, Amir Hakim. Weak baselines and reporting biases lead to overoptimism in machine learning for fluid-related partial differential equations. Nature Machine Intelligence 6, 1256--1269 (2024). \url{https://doi.org/10.1038/s42256-024-00897-5}\par\end{samepage}

\begin{samepage}[15]\hypertarget{ref:15}{} Yilong Dai, Yiming Sun, Shengyu Chen, Jiaqi Gong, Xiaowei Jia, Runlong Yu. PhysDial: Adapting Pretrained Video Models for PDE Simulation under Changing Physical Conditions. Preprint at arXiv:2611.23498 (2026). \url{https://arxiv.org/abs/2611.23498}\par\end{samepage}

\begin{samepage}[16]\hypertarget{ref:16}{} Peiyan Hu, Haodong Feng, Hongyuan Liu, Tongtong Yan, Wenhao Deng, Tianrun Gao et al. RealPDEBench: A Benchmark for Complex Physical Systems with Real-World Data. International Conference on Learning Representations (2026). \url{https://arxiv.org/abs/2601.01829}\par\end{samepage}

\begin{samepage}[17]\hypertarget{ref:17}{} Lennon J. Shikhman. One Operator to Rule Them All? On Boundary-Indexed Operator Families in Neural PDE Solvers. ICLR Workshop on AI \& PDEs (arXiv:2603.01406) (2026). \url{https://arxiv.org/abs/2603.01406}\par\end{samepage}

\begin{samepage}[18]\hypertarget{ref:18}{} Anupam Rawat, Manikandan Padmanaban, Jagabondhu Hazra. COSMOS: Soft Mechanism Mixtures with Verifiable Routing for Long-Horizon PDE Forecasting. Preprint at arXiv:2610.04427 (2026). \url{https://arxiv.org/abs/2610.04427}\par\end{samepage}

\begin{samepage}[19]\hypertarget{ref:19}{} Haoran Zhang, Haixuan Liu, Yong Liu, Yunzhong Qiu, Yuxuan Wang, Jianmin Wang et al. DiTS: Multimodal Diffusion Transformers Are Time Series Forecasters. Preprint at arXiv:2602.06597 (2026). \url{https://arxiv.org/abs/2602.06597}\par\end{samepage}

\begin{samepage}[20]\hypertarget{ref:20}{} Heini Wernli, Marcus Paulat, Martin Hagen, Christoph Frei. SAL---A Novel Quality Measure for the Verification of Quantitative Precipitation Forecasts. Monthly Weather Review 136(11), 4470--4487 (2008). \url{https://doi.org/10.1175/2008MWR2415.1}\par\end{samepage}

\begin{samepage}[21]\hypertarget{ref:21}{} D. Eeltink, H. Branger, C. Luneau, Y. He, A. Chabchoub, J. Kasparian et al. Nonlinear wave evolution with data-driven breaking. Nature Communications 13, 2343 (2022). \url{https://doi.org/10.1038/s41467-022-30025-z}\par\end{samepage}

\begin{samepage}[22]\hypertarget{ref:22}{} Debbie Eeltink. Data Nonlinear wave evolution with data-driven breaking. Zenodo (dataset) (2022). \url{https://doi.org/10.5281/zenodo.6326470}\par\end{samepage}

\begin{samepage}[23]\hypertarget{ref:23}{} Debbie Eeltink. Code Nonlinear wave evolution with data-driven breaking. Zenodo (software, v1) (2022). \url{https://doi.org/10.5281/zenodo.6338618}\par\end{samepage}

\begin{samepage}[24]\hypertarget{ref:24}{} Alex Clerc, Elizabeth Lingkan. Hill of Towie wind farm open dataset. Zenodo, version 2.1.0 (2026). \url{https://doi.org/10.5281/zenodo.22662930}\par\end{samepage}

\begin{samepage}[25]\hypertarget{ref:25}{} Michael F. Howland, Jes\'us Bas Quesada, Juan Jos\'e Pena Mart\'{\i}nez, Felipe Palou Larra\~naga, Neeraj Yadav, Jasvipul S. Chawla et al. Collective wind farm operation based on a predictive model increases utility-scale energy production. Nature Energy 7, 818--827 (2022). \url{https://doi.org/10.1038/s41560-022-01085-8}\par\end{samepage}

\begin{samepage}[26]\hypertarget{ref:26}{} Rafael M Mudafort, paulf81, Chris Bay, misi9170, Rob Hammond, ejsimley et al. NREL/floris: v4.6. Zenodo (software, v4.6) (2025). \url{https://doi.org/10.5281/zenodo.18039100}\par\end{samepage}

\begin{samepage}[27]\hypertarget{ref:27}{} Christopher J. Bay, Paul Fleming, Bart Doekemeijer, Jennifer King, Matt Churchfield, Rafael Mudafort. Addressing deep array effects and impacts to wake steering with the cumulative-curl wake model. Wind Energy Science 8, 401--419 (2023). \url{https://doi.org/10.5194/wes-8-401-2023}\par\end{samepage}

\begin{samepage}[28]\hypertarget{ref:28}{} Steven L. Brunton, Joshua L. Proctor, J. Nathan Kutz. Discovering governing equations from data by sparse identification of nonlinear dynamical systems. Proceedings of the National Academy of Sciences 113, 3932--3937 (2016). \url{https://doi.org/10.1073/pnas.1517384113}\par\end{samepage}

\begin{samepage}[29]\hypertarget{ref:29}{} Samuel H. Rudy, Steven L. Brunton, Joshua L. Proctor, J. Nathan Kutz. Data-driven discovery of partial differential equations. Science Advances 3, e1602614 (2017). \url{https://doi.org/10.1126/sciadv.1602614}\par\end{samepage}

\begin{samepage}[30]\hypertarget{ref:30}{} Daniel A. Messenger, David M. Bortz. Weak SINDy for partial differential equations. Journal of Computational Physics 443, 110525 (2021). \url{https://doi.org/10.1016/j.jcp.2021.110525}\par\end{samepage}

\begin{samepage}[31]\hypertarget{ref:31}{} Kiwon Um, Robert Brand, Yun (Raymond) Fei, Philipp Holl, Nils Thuerey. Solver-in-the-Loop: Learning from Differentiable Physics to Interact with Iterative PDE-Solvers. Advances in Neural Information Processing Systems 33, 6111--6122 (2020). \url{https://proceedings.neurips.cc/paper_files/paper/2020/hash/43e4e6a6f341e00671e123714de019a8-Abstract.html}\par\end{samepage}

\begin{samepage}[32]\hypertarget{ref:32}{} Phillip Lippe, Bas Veeling, Paris Perdikaris, Richard Turner, Johannes Brandstetter. PDE-Refiner: Achieving Accurate Long Rollouts with Neural PDE Solvers. Advances in Neural Information Processing Systems 36, 67398--67433 (2023). \url{https://proceedings.neurips.cc/paper_files/paper/2023/hash/d529b943af3dba734f8a7d49efcb6d09-Abstract-Conference.html}\par\end{samepage}

\begin{samepage}[33]\hypertarget{ref:33}{} Geir Evensen. Data Assimilation: The Ensemble Kalman Filter. Springer, 2nd edn (2009). \url{https://doi.org/10.1007/978-3-642-03711-5}\par\end{samepage}

\begin{samepage}[34]\hypertarget{ref:34}{} Aditi S. Krishnapriyan, Amir Gholami, Shandian Zhe, Robert M. Kirby, Michael W. Mahoney. Characterizing possible failure modes in physics-informed neural networks. Advances in Neural Information Processing Systems 34, 26548--26560 (2021). \url{https://proceedings.neurips.cc/paper/2021/hash/df438e5206f31600e6ae4af72f2725f1-Abstract.html}\par\end{samepage}

\begin{samepage}[35]\hypertarget{ref:35}{} Krithika Manohar, Bingni W. Brunton, J. Nathan Kutz, Steven L. Brunton. Data-Driven Sparse Sensor Placement for Reconstruction: Demonstrating the Benefits of Exploiting Known Patterns. IEEE Control Systems Magazine 38(3), 63--86 (2018). \url{https://doi.org/10.1109/MCS.2018.2810460}\par\end{samepage}

\begin{samepage}[36]\hypertarget{ref:36}{} Tom Rainforth, Adam Foster, Desi R. Ivanova, Freddie Bickford Smith. Modern Bayesian Experimental Design. Statistical Science 39(1), 100--114 (2024). \url{https://doi.org/10.1214/23-STS915}\par\end{samepage}

\begin{samepage}[37]\hypertarget{ref:37}{} Alen Alexanderian. Optimal experimental design for infinite-dimensional Bayesian inverse problems governed by PDEs: a review. Inverse Problems 37(4), 043001 (2021). \url{https://doi.org/10.1088/1361-6420/abe10c}\par\end{samepage}

\begin{samepage}[38]\hypertarget{ref:38}{} Hyungjin Chung, Jeongsol Kim, Michael T. McCann, Marc L. Klasky, Jong Chul Ye. Diffusion Posterior Sampling for General Noisy Inverse Problems. International Conference on Learning Representations (2023). \url{https://arxiv.org/abs/2209.14687}\par\end{samepage}

\begin{samepage}[39]\hypertarget{ref:39}{} Tianyu Zhang, Xinyu Wang, Zhenghan Tai, Xiao-Wen Chang, Yoshua Bengio. Evaluating Predictor-Corrector Dependence in Hard-Constrained Climate Emulators. Preprint at arXiv:2610.23561 (2026). \url{https://arxiv.org/abs/2610.23561}\par\end{samepage}

\begin{samepage}[40]\hypertarget{ref:40}{} Edward N. Lorenz, Kerry A. Emanuel. Optimal Sites for Supplementary Weather Observations: Simulation with a Small Model. Journal of the Atmospheric Sciences 55(3), 399--414 (1998). \url{https://doi.org/10.1175/1520-0469(1998)055%3C0399:OSFSWO%3E2.0.CO;2}\par\end{samepage}

\begin{samepage}[41]\hypertarget{ref:41}{} Fran\c{c}ois Rozet, Gilles Louppe. Score-based Data Assimilation. Advances in Neural Information Processing Systems 36, 40521--40541 (2023). \url{https://doi.org/10.52202/075280-1763}\par\end{samepage}

\begin{samepage}[42]\hypertarget{ref:42}{} Ruichen Xu, Siyao Wang, Fang Wan, Jiacheng Qiu, Wenhan Gao, Jiaxing Zhang et al. SCOPE: Observation-Conditioned Full-Target Prediction for Sparse PDE Inference. Preprint at arXiv:2609.36527 (2026). \url{https://arxiv.org/abs/2609.36527}\par\end{samepage}

\begin{samepage}[43]\hypertarget{ref:43}{} Cyrus Neary, Ufuk Topcu. Compositional Learning of Dynamical System Models Using Port-Hamiltonian Neural Networks. Proceedings of Machine Learning Research 211, 679--691 (2023). \url{https://proceedings.mlr.press/v211/neary23a.html}\par\end{samepage}

\begin{samepage}[44]\hypertarget{ref:44}{} Arthur N. Montanari, Chao Duan, Luis A. Aguirre, Adilson E. Motter. Functional observability and target state estimation in large-scale networks. Proceedings of the National Academy of Sciences 119, e2113750119 (2022). \url{https://doi.org/10.1073/pnas.2113750119}\par\end{samepage}

\begin{samepage}[45]\hypertarget{ref:45}{} William Peebles, Saining Xie. Scalable Diffusion Models with Transformers. Proceedings of the IEEE/CVF International Conference on Computer Vision, 4195--4205 (2023). \url{https://openaccess.thecvf.com/content/ICCV2023/html/Peebles_Scalable_Diffusion_Models_with_Transformers_ICCV_2023_paper.html}\par\end{samepage}

\begin{samepage}[46]\hypertarget{ref:46}{} Ashish Vaswani, Noam Shazeer, Niki Parmar, Jakob Uszkoreit, Llion Jones, Aidan N. Gomez et al. Attention Is All You Need. Advances in Neural Information Processing Systems 30 (2017). \url{https://proceedings.neurips.cc/paper/2017/hash/3f5ee243547dee91fbd053c1c4a845aa-Abstract.html}\par\end{samepage}

\begin{samepage}[47]\hypertarget{ref:47}{} Yaron Lipman, Ricky T. Q. Chen, Heli Ben-Hamu, Maximilian Nickel, Matt Le. Flow Matching for Generative Modeling. International Conference on Learning Representations (2023). \url{https://arxiv.org/abs/2210.02747}\par\end{samepage}

\begin{samepage}[48]\hypertarget{ref:48}{} Tianhong Li, Kaiming He. Back to Basics: Let Denoising Generative Models Denoise. Proceedings of the IEEE/CVF Conference on Computer Vision and Pattern Recognition, 36115--36125 (2026). \url{https://openaccess.thecvf.com/content/CVPR2026/html/Li_Back_to_Basics_Let_Denoising_Generative_Models_Denoise_CVPR_2026_paper.html}\par\end{samepage}

\begin{samepage}[49]\hypertarget{ref:49}{} M. Raissi, P. Perdikaris, G.E. Karniadakis. Physics-informed neural networks: A deep learning framework for solving forward and inverse problems involving nonlinear partial differential equations. Journal of Computational Physics 378, 686--707 (2019). \url{https://doi.org/10.1016/j.jcp.2018.10.045}\par\end{samepage}

\begin{samepage}[50]\hypertarget{ref:50}{} George Em Karniadakis, Ioannis G. Kevrekidis, Lu Lu, Paris Perdikaris, Sifan Wang, Liu Yang. Physics-informed machine learning. Nature Reviews Physics 3, 422--440 (2021). \url{https://doi.org/10.1038/s42254-021-00314-5}\par\end{samepage}

\begin{samepage}[51]\hypertarget{ref:51}{} Tilmann Gneiting, Adrian E Raftery. Strictly Proper Scoring Rules, Prediction, and Estimation. Journal of the American Statistical Association 102, 359--378 (2007). \url{https://doi.org/10.1198/016214506000001437}\par\end{samepage}

\begin{samepage}[52]\hypertarget{ref:52}{} Tilmann Gneiting, Fadoua Balabdaoui, Adrian E. Raftery. Probabilistic Forecasts, Calibration and Sharpness. Journal of the Royal Statistical Society Series B: Statistical Methodology 69, 243--268 (2007). \url{https://doi.org/10.1111/j.1467-9868.2007.00587.x}\par\end{samepage}

\begin{samepage}[53]\hypertarget{ref:53}{} C. A. T. Ferro. Fair scores for ensemble forecasts. Quarterly Journal of the Royal Meteorological Society 140, 1917--1923 (2014). \url{https://doi.org/10.1002/qj.2270}\par\end{samepage}

}
\end{document}